\documentclass[10pt]{article}
\usepackage[preprint]{tmlr}
\usepackage[utf8]{inputenc}
\usepackage{amsmath,amssymb}
\usepackage{graphicx}
\usepackage{booktabs,array}
\usepackage{hyperref}
\usepackage{url}
\hypersetup{hidelinks,pdftitle={A Neuron Is Not a Feature, and a Feature Has No Edge: Building Elements in One Block of FLUX.2},pdfauthor={Daniel Koehler},pdfcreator={},pdfproducer={}}
\pdfsuppressptexinfo=-1 \pdfinfoomitdate=1 \pdftrailerid{}
\providecommand{\tightlist}{\setlength{\itemsep}{0pt}\setlength{\parskip}{0pt}}

\title{A Neuron Is Not a Feature, and a Feature Has No Edge: Building Elements in One Block of FLUX.2}

\author{\name Daniel Koehler \email daniel.koehler@utexas.edu \\
      \addr School of Architecture, The University of Texas at Austin}

\begin{document}
\maketitle

\begin{abstract}
Whether the hidden neurons of a large network can be read one by one is disputed: one account, superposition, holds that
features are directions shared among polysemantic neurons, another that most neurons have one job. We put
both to the native MLP neurons of an image generator, FLUX.2 {[}dev{]}, in one early block, with a building
element that can be marked in the image from outside the model: the chimney. Read from its strongest images,
a neuron looks like a chimney neuron; counted from 503 marked chimneys, no neuron exceeds its threshold at half of them. What the block holds at a chimney is a shift of its activation with a shape and no edge: half of it lies on 65 of 18,432 neurons (223 for a random direction with the neurons' spreads), the rest thins out over the whole block, and the number of chimney neurons is whatever the bar makes it. About half of the shift (51\%) is written by neurons that fall. One direction, a hundred neurons fitted together and one
feature of a sparse dictionary read the chimney equally well, twice as well as the best neuron. The reading is not needed: with the neurons or the direction held at the image's mean through all of
denoising, blind readers mark 128 and 121 of 132 chimneys again, against 118 to 127 under controls of equal
size. In this block a building element is neither a neuron nor a set of neurons: it is a graded profile that
every method reads and none exhausts. This is superposition in the sense of features that are not neurons; whether the block holds more features than neurons is not shown. For the reading of neurons it follows that an element is better counted at marks made outside the model, against a range of bars and a random basis, than at a neuron's strongest images. For design with such models it follows that a building element exists as a part in the drawing, not as a unit of the block that a tool could switch.

\end{abstract}

\section{Introduction}\label{introduction}

Ask an image generator for an English market town and it draws brick fronts, tiled roofs and chimneys.\footnote{AI assistants (large language models with tools) were used throughout this work: to write and run the analysis code, to propose and run some of the controls, to mark elements in images as blind readers (Sections~3.3 and 7), and to draft and edit the text. The author set the questions, decided what was measured and what is claimed, and is responsible for the content.} Where,
inside the model, is the chimney? The question has two standard answers, and they disagree.

The first answer is superposition. A network stores more features than it has neurons by letting features
share neurons, so that a feature is a direction among many neurons and a single neuron responds to several
unrelated things (Elhage et al., 2022; Scherlis et al., 2022). On this account one trains a sparse dictionary
on the activations and reads its latents (Bricken et al., 2023; Cunningham et al., 2023), and much
interpretability work on diffusion models follows this route or a near one (Surkov et al., 2024; Shabalin
et al., 2025; Huang et al., 2025; Mazur et al., 2026). The second answer is recent: an essay and a companion
study argue that polysemanticity in the early model organisms came largely from tools, architecture and
training, and that most neurons, read pole by pole, have one job or two related ones (Cammarata, 2026; Tigges
et al., 2026). Psychophysical evidence on classifiers points the other way (Colin et al., 2024).

To our knowledge the dispute has not reached the native neurons of a large image generator. The one study we
found that scores the MLP neurons of a FLUX model does so as a baseline that dictionaries beat on an
automated score (Shabalin et al., 2025). This paper counts instead. In one block of FLUX.2 {[}dev{]} (Black Forest Labs, 2025), with every neuron of the block measured at every token of the images in question, it asks one thing: how do the 18,432 neurons respond where a chimney is drawn?

A building element serves the count well: a chimney occupies a few tokens of an image and recurs across thousands of images of different places, and such elements are what a visual corpus knows of a city (Doersch et al., 2012). Above all, a chimney can be marked in the finished image by someone who never sees an
activation, so that the thing counted is not chosen by the neurons that are counted.

The question matters beyond interpretability. Architecture has described buildings by their elements since its treatises: column, window, roof, chimney. Designers now prompt, critique and teach with models that draw such elements on request, and that vocabulary assumes the model holds the element as a part. Whether it does decides what a designer can control. If a chimney were a neuron, a tool could switch it; if it is spread over the block, the element exists as a part only in the drawing. For the chimney this block gives the second answer: held at the image's mean in every step of drawing, its neurons and its direction leave the chimney in the image (Section~7). A window of a house front is a second example: 94 neurons answer at it, and one of them answers elsewhere to palm crowns and to cats at walls (Figure~1). Section~9 reads the findings for architecture.

The result is four statements, each with its control, and they give the paper its order.

\begin{enumerate}
\def\labelenumi{\arabic{enumi}.}
\tightlist
\item
  \textbf{Not a neuron} (Section~4). At spots that neurons single out, 15 neurons exceed their threshold at the
  token and 0 elsewhere. At 503 chimneys marked from outside, 12 do at a chimney's strongest cell against 5
  in an unmarked window, and no neuron does at half of the chimneys. The neurons found first are precise
  and partial: where one responds there is a chimney, and at most chimneys it does not respond.
\item
  \textbf{No edge} (Section~5). The mean shift of the block at a chimney has half of its squared length on
  65 neurons and the rest spread over all of them (Figure~4). A count of the element's neurons exists only
  relative to a bar, and moves with the bar without a step. Random directions stand out at a chimney nearly
  as often as neurons; one direction, a hundred neurons and one dictionary feature read it equally well.
\item
  \textbf{Two sides} (Section~6). 51\% of the shift is carried by neurons that fall at a chimney, and a falling
  neuron finds chimneys about as well as a rising one. Tables of maxima, the common way to read neurons, see half.
\item
  \textbf{Read, not needed} (Section~7). Held at the image's mean in every denoising step, neither the neurons
  nor the direction remove the chimney from the image, judged by readers who do not know what was changed.
\end{enumerate}

Against the two accounts this is a third position and not a middle one: the element is neither one neuron per feature nor one of a set of separate atoms that a dictionary would list. It is a graded profile over the block, nearer to the neurons than to arbitrary axes, which every method reads and none exhausts.

\begin{figure}[p]
\centering
\includegraphics[width=\linewidth,height=0.78\textheight,keepaspectratio]{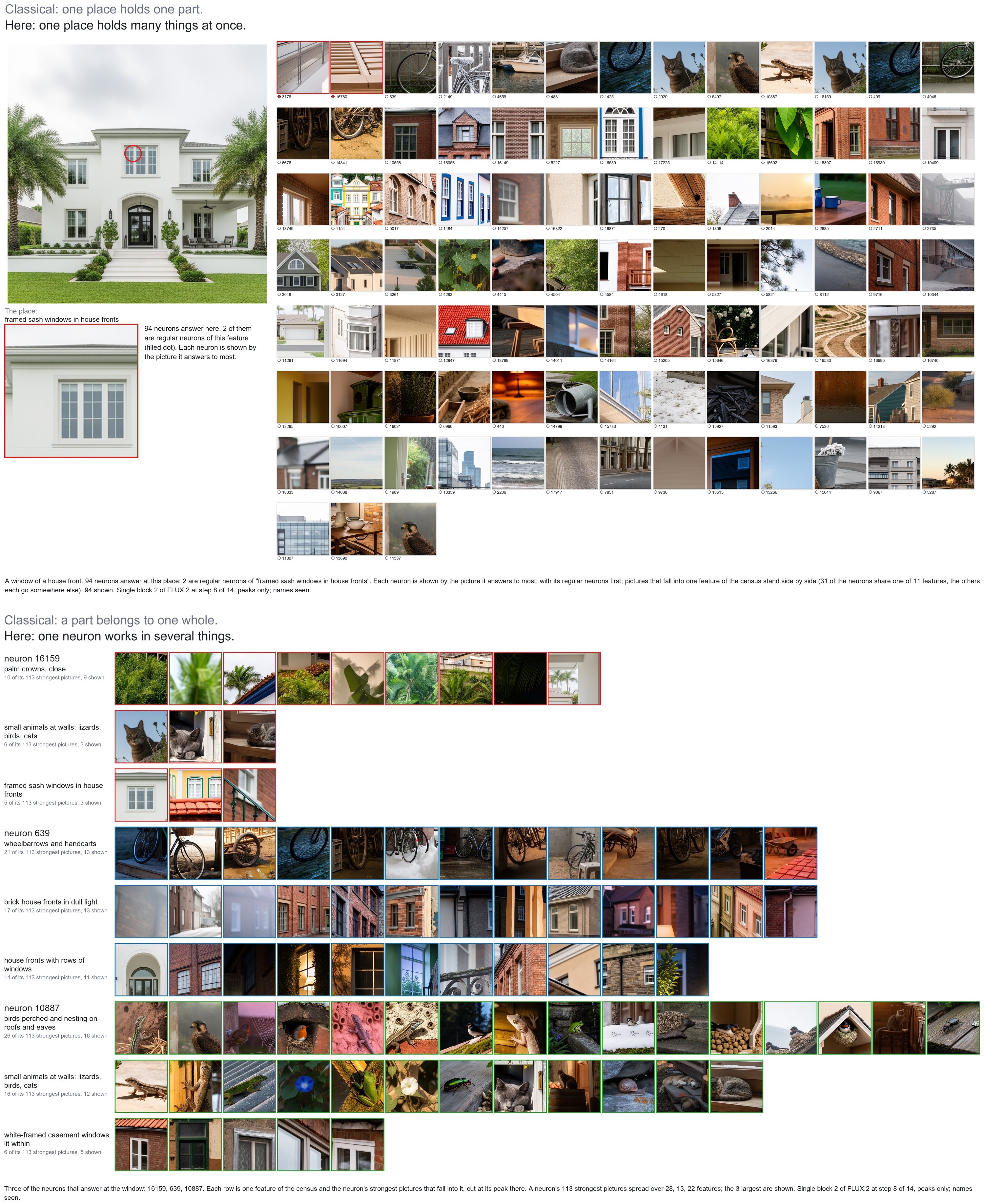}
\caption{\textbf{One place holds many things; one neuron works in several things.} (a) A window of a house front, one image of the corpus (the cell ringed). 94 neurons of s2 answer there, 2 of them regular neurons of the census group ``framed sash windows in house fronts'' (filled dot: a neuron that answers at a tenth of the group's places or more). Each neuron is shown by the image it answers to most: windows and brick fronts, but also wheels, cats, a lizard, a hawk. (b) Three of these neurons, 16159, 639 and 10887; each row is one census group and the neuron's strongest images that fall into it. The 113 strongest images of the three spread over 28, 13 and 22 groups; the three largest are shown. Neuron 16159: palm crowns 10, small animals at walls 6, framed sash windows 5. Read from peaks (one value and one cell per neuron and image), which undercounts; names by eye; the lines at the top of each panel are the sheet's own titles.}
\end{figure}

What the paper does not claim: that the counts hold in other blocks, at other steps or at full precision
(Appendix~E has two more blocks and the last step, for the chimney); that the block holds more features than
neurons; that marks made by a model and checked on 25 images are as good as a person's; or that the names in
the figures are more than labels.

\section{Related work}\label{related-work}

\textbf{Superposition and dictionaries.} Elhage et al.~(2022) show in a toy model that sparse features are stored
in superposition and that this produces polysemantic neurons; Scherlis et al.~(2022) relate it to the
capacity a feature takes up. Sparse autoencoders are the usual remedy (Cunningham et al., 2023; Bricken
et al., 2023; Gao et al., 2024), also in early vision, where they recover curve detectors that single neurons
do not show (Gorton, 2024). Gurnee et al.~(2023) count, with sparse probes and without a dictionary, how many
neurons of a language model a feature needs; Section~5.4 uses their form of test.

\textbf{Native neurons.} The Circuits work read neurons of an image classifier directly and met polysemantic ones
(Olah et al., 2020); Bau et al.~(2017) scored the units of classifiers against labelled regions, and Bau
et al.~(2018) did the same for a generator, with interventions. Gandelsman et al.~(2024) describe the neurons
of CLIP through their second-order effects and report them polysemantic. Cammarata (2026) and Tigges et al.
(2026) argue for classifiers and language models that most neurons have one job once the two poles of a
neuron are read apart and its visualisation is corrected. Their evidence does not include a diffusion model.

\textbf{Diffusion models.} Dictionaries have been trained on the U-Net of SDXL Turbo (Surkov et al., 2024), on
FLUX.1 (Shabalin et al., 2025), on diffusion transformers (Huang et al., 2025; Xu et al., 2026) and across
the denoising steps (Tinaz et al., 2025); transcoders replace the MLPs of the double-stream blocks of FLUX.1
{[}schnell{]} (Mazur et al., 2026). Work on single neurons of diffusion models has aimed at editing: clusters of
neurons selected for one subject (Liu et al., 2023), neurons of the cross-attention layers that carry a
memorised image (Hintersdorf et al., 2024). Helbling et al.~(2025) read concepts from the attention outputs
of diffusion transformers at single tokens. We found no study of the native MLP neurons of FLUX.2, and none
that counts at single image tokens how many neurons respond to a thing in a diffusion transformer.

\textbf{Reading by example.} Showing a unit through the images it responds to goes back to feature visualisation
and activation atlases (Olah et al., 2017; Carter et al., 2019), with automated descriptions after them
(Hernandez et al., 2022; Oikarinen and Weng, 2022). Figure~4 uses that form for an element instead of a
unit. Vision transformers also set some tokens apart for internal computation (Darcet et al., 2023; Jiang
et al., 2025; for diffusion transformers Wu et al., 2026, and Starodubcev et al., 2026); we meet a related
effect when choosing the block (Appendix~A) and do not pursue it here.

\section{Setting and method}\label{setting-and-method}

\subsection{Model and images}\label{model-and-images}

FLUX.2 {[}dev{]} is a rectified-flow transformer (Black Forest Labs, 2025). As loaded here (4-bit NF4 weights,
the \texttt{diffusers} implementation) it has 8 double-stream blocks followed by 48 single-stream blocks at a hidden
width of 6,144; every block has an MLP with 18,432 hidden neurons of a gated form whose output is signed
(Shazeer, 2020). We write s0 to s47 for the single-stream blocks and read s2, the third; Appendix~A says why.
An image of 768 by 768 pixels has 48 by 48 = 2,304 image tokens of 16 pixels, which we also call cells.

The images are those of a public corpus of generated images of places (Koehler, 2026). We use its subset of
10,000 images of 2,000 places and draw each again with the corpus's prompt, seed and settings (14 steps,
guidance 4), recording the output of the MLP's gated nonlinearity with forward hooks while the model draws.
The recorded residual agrees with the published one at a cosine of 0.999999 at the median over all 10,000
images (minimum 0.9966). Further images come from written prompts (Appendix~F). All activations are taken at
the eighth of 14 denoising steps unless stated; what a token shows is read from the finished image at that
token. Appendix~E repeats the main count at the last step, where the two nearly coincide.

No image with a motif that can be read as religious, political, racial or gendered is used, as an example or
in a count: a screen by caption words and by eye leaves 5,337 of the 10,000 images (Appendix~B).

\subsection{What is recorded}\label{what-is-recorded}

Three captures of the output of the MLP's gated nonlinearity are used. \textbf{Peaks}: in all 56 blocks and all 10,000 images, per neuron and image its largest
value over the 2,304 tokens and the token where it occurs. \textbf{Points}: in s0 to s2, every neuron, signed, at
34,515 listed tokens of 461 images. \textbf{Grids}: every neuron of s2 at every token, for the 307 images of
Section~3.3 (also in s0 and s1 and at the last step) and for 938 further images used in Section~5.5. Where
two captures hold the same value they agree bit for bit (2,089,274 values of peaks against points; 33,951,744
maxima of the grids against the peaks).

\subsection{Marks from outside the model}\label{marks-from-outside-the-model}

The elements are marked without any activation in view. We chose 307 images by words only: 217 of the corpus
by the caption they were drawn from (a chimney named in 97, a utility pole in 37, a dormer in 11, a lamp in
10, a downpipe or gutter in 2, none of these in 60) and 90 from written prompts that ask for a chimney, a
gutter or a lamp. The marking is of cells of the 48 by 48 grid, for five elements, a cell being marked when
the element fills about a quarter of it; a connected group of marked cells is an instance. All 307 images
were marked by readers: instances of a vision-language model that saw only the image with the grid drawn on
it and the rule, under a name that says nothing, and returned rectangles of cells; one reader per image. The
author marked 25 of the images by hand, also under neutral names. On these a reader met 41 of the author's 43
chimneys and the author met 48 of the reader's 52; cell for cell, 59\% of the cells that either marked were marked by both. A
second reader agreed with the author to the same degree (57\%), the two readers with each other at 69\%. Only
the chimney marks are validated against a person. The readers marked 503 chimneys in 165 images of 98 places,
104 utility poles and 138 lamps.

\subsection{Threshold and bar}\label{threshold-and-bar}

The study's \textbf{threshold} follows common practice: a neuron exceeds it in an image when the image is among
its 160 strongest of the 5,337 by its peak, and at a token when its value there is above the 160th peak. It
is a quantile, with consequences by arithmetic (every neuron has 160 such images whatever it responds to;
Appendix~B). Section~4 uses it because it is how neurons are usually read. Section~5 then replaces it by a
family of bars set from outside the neuron's own strongest images: the value that one in 10, 100 or 1,000
unmarked cells of the 307 images exceed. Detection rates are given at such bars: the share of an element's
cells that a reading finds while one in 1,000, or one in 100, unmarked cells is found too.

\subsection{Checks}\label{checks}

Every script that counts has a test on planted data. Three counts were made twice by separate code: those of Section~4.1, the profile of Section~5.1 on the 238 images of Figure~4, and the blind count of Section~7. The other counts of Sections~4.2, 5 and 6 are each one run. Where a later check corrected an
earlier number we report the corrected number.

\section{Not a neuron}\label{not-a-neuron}

\subsection{Seen from the neurons}\label{seen-from-the-neurons}

The usual way to find a feature starts from a neuron: one takes its strongest images and looks at what they
share (Figure~2). Three neurons of s2 read in this way give 435 spots, an image and a token each, which a
sorting by co-responding neurons divides into four groups per neuron; 209 of the spots, in 157 images of 60
places, fall into groups that by eye show chimney stacks (Appendix~C). These spots were found through
neurons, and through neurons that respond together. Figure~3 shows them with the 16 neurons that are on at most of them, and what else those neurons answer to.

\begin{figure}[t]
\centering
\includegraphics[width=\linewidth,height=0.78\textheight,keepaspectratio]{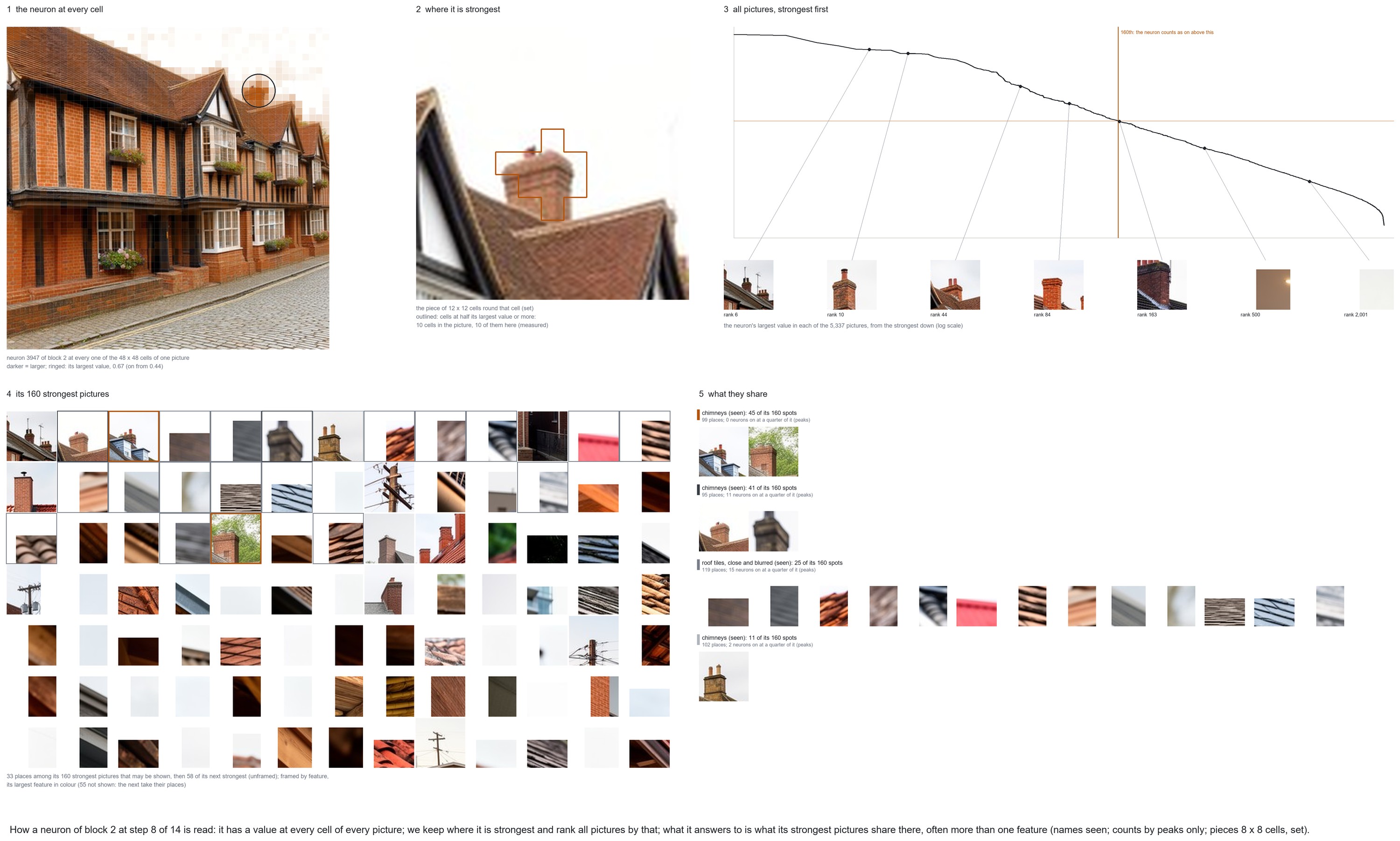}
\caption{\textbf{How a neuron is usually read.} Neuron 3947 of s2 at step 8 of 14, one of the three neurons of Appendix~C.2, in five steps: its value at every cell of one image; the piece of the image where it is strongest; its largest value in each of the 5,337 images, with the 160th marked as its threshold; its 160 strongest images; and what they share. Of the 160, 97 fall into chimney groups of the census, 25 into tiled roofs seen close, 8 into dark wood and 7 into utility poles (Appendix~F.2). Read from peaks; names by eye.}
\end{figure}

At the token of such a spot a median of 15 neurons exceed their threshold (quartiles 9 to 25), and 41 within
one token (28 to 61). At 29,504 other tokens of the same images the median is 0 and the mean 1.5. Over the
209 spots, counted within one token, 125 neurons exceed their threshold at a tenth of them or more, 38 at a
quarter and 5 at half. One of the three neurons finds 59\% of the spots among other tokens at one false alarm
in a thousand (Appendix~D). Seen from the neurons, then, the chimney is a thing of theirs: fifteen of them answer where it stands, none elsewhere, and one of them finds most of it.

\begin{figure}[t]
\centering
\includegraphics[width=\linewidth,height=0.78\textheight,keepaspectratio]{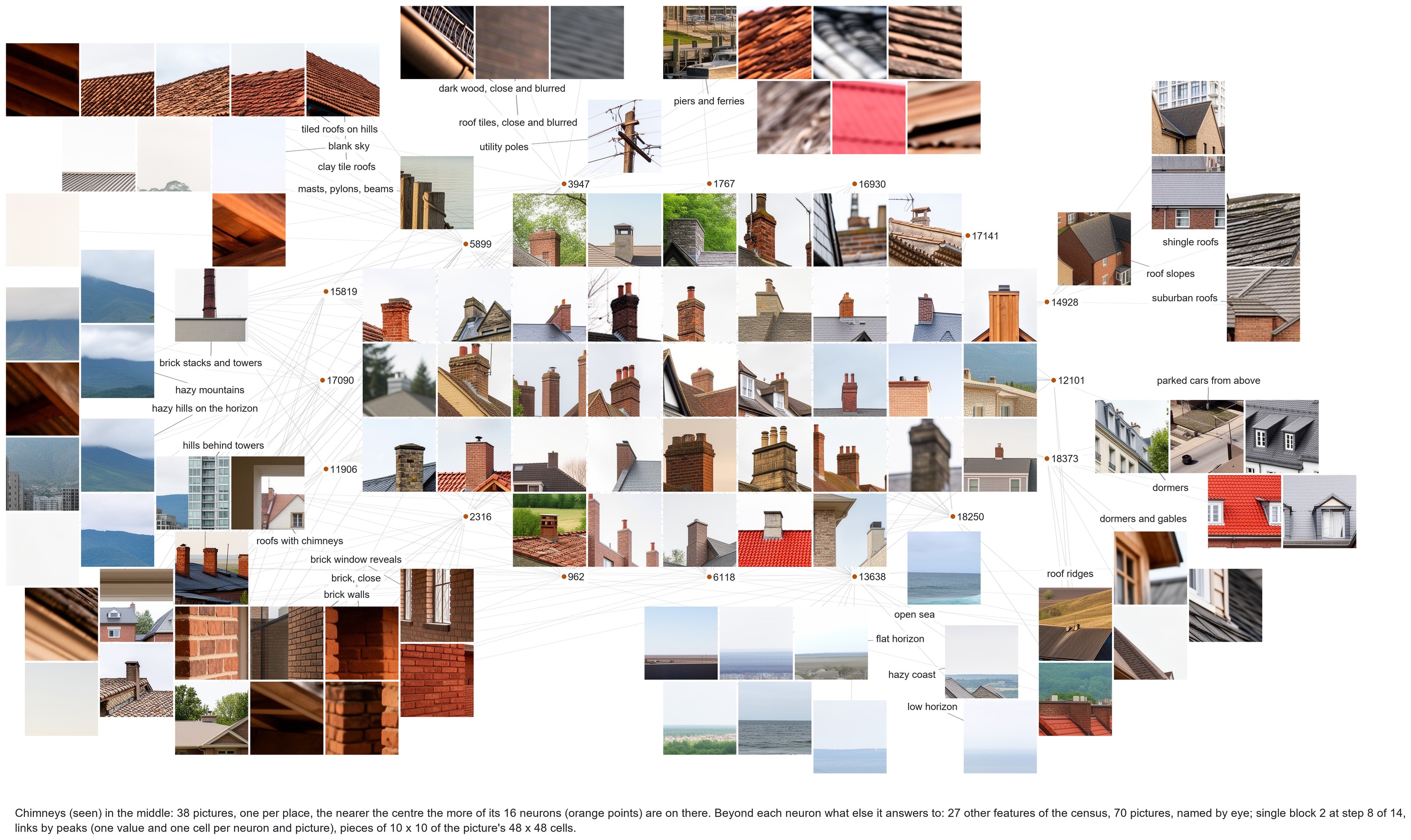}
\caption{\textbf{The chimney and its neurons.} Chimney spots in the middle (38 images, one per place); round them the 16 chimney neurons of Appendix~C (those above threshold at the most of the 209 spots, read with full values); the nearer a piece stands to the centre, the more of the 16 are on there. Beyond each neuron, what else it answers to: 27 other groups of the census, 70 images, named by eye. Links read from peaks.}
\end{figure}

\subsection{Seen from the chimneys}\label{seen-from-the-chimneys}

The same block looks different from the 503 chimneys that readers marked (Section~3.3; Table~1).

\textbf{The count is smaller.} At a chimney's strongest cell 12 neurons exceed their threshold (quartiles 5 to
21), against 5 (2 to 12) at the strongest cell of an unmarked window of the same height and width in the
same image. The 15 against 0 of Section~4.1 was the view from the neurons' own strongest spots.

\textbf{No neuron responds at most chimneys.} Counting a neuron at a chimney when it exceeds its threshold within
one cell of it, 82 neurons do so at a tenth or more of the 503 chimneys, 4 at a quarter and none at half. Of
the chimneys 22 have no neuron above threshold at any of their cells.

\textbf{The neurons found first are precise and partial.} For the 38 neurons of Section~4.1, 87\% of the cells at
which a neuron exceeds its threshold in these images lie on a marked chimney (median; quartiles 81 to 92\%).
Each of them does so at 16\% of the chimneys (13 to 20\%). Where such a neuron is above its threshold there is
a chimney; at most chimneys it is not above its threshold.

\begin{table}[!ht]
\caption{One block, two views. Left: spots singled out by three neurons. Right: chimneys marked in the image without any activation in view. Thresholds as in Section~3.4; instances counted within one token or cell.}
\vspace{4pt}
\centering
\small
\begin{tabular}{@{}>{\raggedright\arraybackslash}p{6.9cm}>{\raggedright\arraybackslash}p{4.1cm}>{\raggedright\arraybackslash}p{4.6cm}@{}}
\toprule
\multicolumn{1}{@{}>{\raggedright\arraybackslash}b{6.9cm}}{} & \multicolumn{1}{>{\raggedright\arraybackslash}b{4.1cm}}{from the neurons (209 spots)} & \multicolumn{1}{>{\raggedright\arraybackslash}b{4.6cm}@{}}{from the chimneys (503 marked)} \\
\midrule
neurons above threshold at the element & 15 at the token & 12 at the strongest cell \\
at the comparison & 0 at other tokens & 5 in an unmarked window \\
neurons at a tenth, a quarter, half of the instances & 125, 38, 5 & 82, 4, 0 \\
\bottomrule
\end{tabular}
\end{table}

The usual method cannot see the right-hand column: it never visits the chimneys a neuron missed. On
the author's own 25 images the counts are 11 against 6, with the 38 neurons at 90\% of their cells on a
chimney and each at 19\% of the chimneys; utility poles and lamps give 15 against 3 and 18 against 5
(Appendix~E, which also has the last denoising step and blocks s0 and s1: no neuron at half of the chimneys
in any of them).

\section{No edge}\label{no-edge}

Section~4 counted neurons above a threshold. What is there to count? This section reads the 307 images at every cell, uses no threshold of the neurons' own, and sets beside every statement about neurons the same statement about other axes.

\subsection{The shape of the shift}\label{the-shape-of-the-shift}

Take the mean of the block's 18,432 values over the 29,505 cells that readers marked as chimney and subtract
the mean over the 606,739 cells that are within one cell of no marked element. The difference is the
chimney's shift, a vector over the neurons; a neuron's share is the square of its entry over the sum of all
squares. Half of the shift lies on 65 neurons (95\% interval over places 50 to 78), three quarters on 433 and
nine tenths on 2,066. The largest single share is 7\%, on a neuron that falls at chimneys. Figure~4 draws this for the 238 images that Section~7
uses to fix its direction, where half lies on 60 neurons: a core of a few dozen, and a tail that does not
end before the block does.

\begin{figure}[t]
\centering
\includegraphics[width=\linewidth,height=0.78\textheight,keepaspectratio]{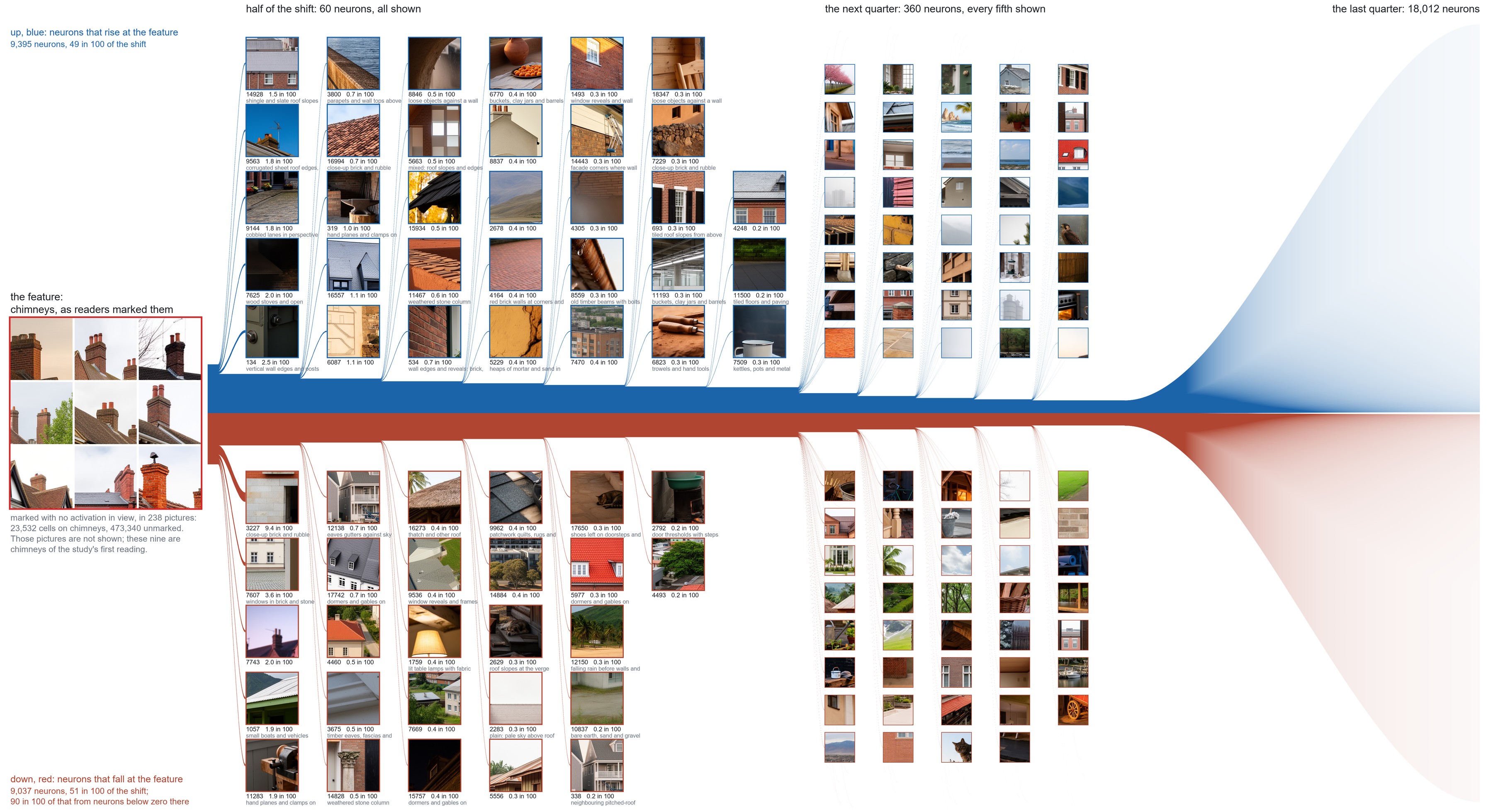}
\caption{\textbf{A building element in one block: a shift with a shape and no edge.} Left: chimneys as readers marked them, with no activation in view. The band is the chimney's shift in block s2 (the mean over 23,532 chimney cells less the mean over 473,340 unmarked cells, in the 238 images of Section~7). It thins as neurons leave it, upward for neurons that rise at a chimney, downward for neurons that fall; a strand is as thick as the neuron's share. Each neuron is shown by the image it responds to most. Sixty neurons hold half of the shift here (65 on all 307 images; Section~5.1), the next 360 a quarter, the other 18,012 the rest. Labels under the images are given by eye. The marked images are not shown: the nine pieces at the left are chimney spots of Section~4.1.}
\end{figure}

How concentrated is that? A direction drawn at random has half of its squared length on 2,289 neurons. The neurons of
this block write with very unequal spreads, so a fairer random direction, one scaled by each neuron's spread
over unmarked cells, has half on 223. The chimney is three to four times more gathered than that. Measured
the other way, with every neuron in units of its own spread, half of the chimney's shift lies on 1,533
neurons (1,373 to 1,632) against 2,289: one and a half times more gathered than chance. Both are true, and they answer different questions: what the block writes at a chimney is gathered on a few dozen neurons that write large, while which neurons tell a chimney from its surroundings is a matter of thousands (Figure~5).

\begin{figure}[t]
\centering
\includegraphics[width=\linewidth,height=0.78\textheight,keepaspectratio]{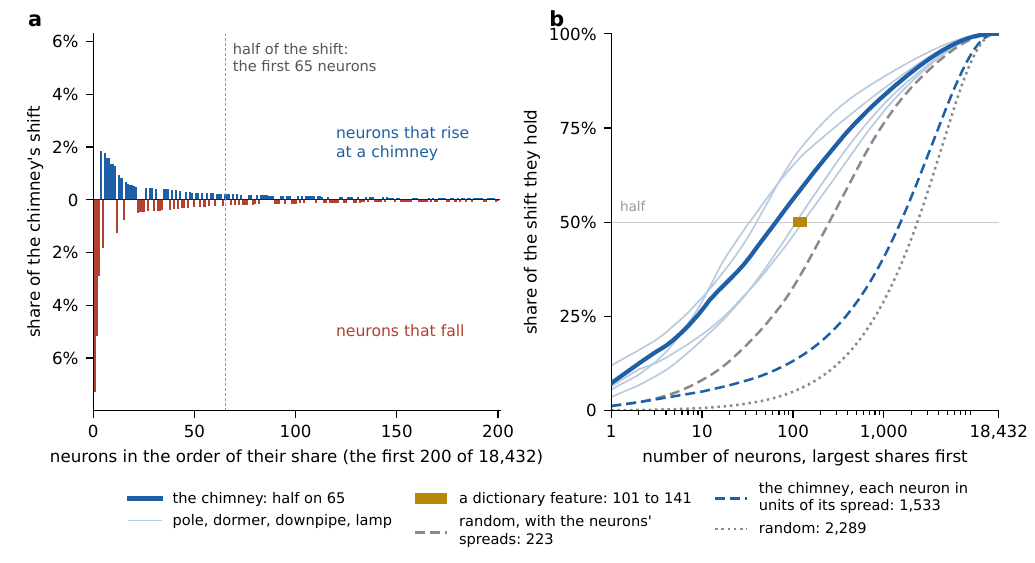}
\caption{\textbf{The shape of the chimney's shift.} (a) The 200 largest shares of the shift in order, upward for neurons whose mean is higher at chimney cells, downward for neurons whose mean is lower; the three largest fall. (b) The share of the shift held by the neurons with the largest shares. Half lies on 65 neurons for the chimney, on 223 for a random direction with the neurons' spreads and on 2,289 for a random direction; with each neuron in units of its spread, on 1,533. Half of a dictionary feature's direction lies on 101 to 141 neurons (medians of four dictionaries).}
\end{figure}

\begin{table}[!ht]
\caption{The shape of an element's shift in s2. The number of neurons that hold half of the squared difference of means between an element's marked cells and unmarked cells, in the block's units and with each neuron in units of its spread over unmarked cells; and the share of the shift carried by neurons whose mean is lower at the element. Only the chimney marks are validated against a person.}
\vspace{4pt}
\centering
\small
\begin{tabular}{@{}>{\raggedright\arraybackslash}p{6.4cm}>{\raggedleft\arraybackslash}p{1.4cm}>{\raggedleft\arraybackslash}p{1.7cm}>{\raggedleft\arraybackslash}p{1.7cm}>{\raggedleft\arraybackslash}p{1.6cm}>{\raggedleft\arraybackslash}p{1.6cm}@{}}
\toprule
\multicolumn{1}{@{}>{\raggedright\arraybackslash}b{6.4cm}}{element} & \multicolumn{1}{>{\raggedleft\arraybackslash}b{1.4cm}}{cells} & \multicolumn{1}{>{\raggedleft\arraybackslash}b{1.7cm}}{half of the shift on} & \multicolumn{1}{>{\raggedleft\arraybackslash}b{1.7cm}}{95\% over places} & \multicolumn{1}{>{\raggedleft\arraybackslash}b{1.6cm}}{in units of spread} & \multicolumn{1}{>{\raggedleft\arraybackslash}b{1.6cm}@{}}{on falling neurons} \\
\midrule
chimney & 29,505 & 65 & 50 to 78 & 1,533 & 51\% \\
utility pole & 2,434 & 34 & 29 to 39 & 1,067 & 39\% \\
dormer & 7,695 & 40 & 32 to 48 & 1,171 & 34\% \\
downpipe or gutter & 18,583 & 109 & 88 to 144 & 1,744 & 44\% \\
lamp & 3,978 & 129 & 98 to 144 & 977 & 42\% \\
a random direction with the neurons' spreads &  & 223 &  &  &  \\
a random direction &  & 2,289 &  & 2,289 &  \\
\bottomrule
\end{tabular}
\end{table}

The five elements have shapes of the same kind and different directions. The cosine between two elements'
shifts lies between \(-0.02\) and 0.37 (chimney and utility pole 0.06), and of the neurons that hold half of the
chimney's shift and half of the pole's, 4 are the same.

\subsection{The count is a function of the bar}\label{the-count-is-a-function-of-the-bar}

``How many neurons respond to chimneys'' has an answer only for a bar. For each neuron and each marked chimney
we take the neuron's largest value over the chimney's cells, and count the neuron at the chimney when that
value is above a bar. The bars are the value that one in 10, 100 or 1,000 unmarked cells exceed, and the
study's threshold of Section~3.4, which about one unmarked cell in 8,500 exceeds. As a control, the shape of
every chimney is laid at random on unmarked cells of the same image (486 windows; Table~3).

\begin{table}[!ht]
\caption{The number of ``chimney neurons'' for four bars. A neuron is counted at a chimney when its largest value over the chimney's cells is above the bar.}
\vspace{4pt}
\centering
\small
\begin{tabular}{@{}>{\raggedright\arraybackslash}p{3.9cm}>{\raggedleft\arraybackslash}p{2.5cm}>{\raggedleft\arraybackslash}p{1.6cm}>{\raggedleft\arraybackslash}p{1.6cm}>{\raggedleft\arraybackslash}p{2.1cm}>{\raggedleft\arraybackslash}p{2.7cm}@{}}
\toprule
\multicolumn{1}{@{}>{\raggedright\arraybackslash}b{3.9cm}}{bar} & \multicolumn{1}{>{\raggedleft\arraybackslash}b{2.5cm}}{neurons at a tenth of the 503 chimneys} & \multicolumn{1}{>{\raggedleft\arraybackslash}b{1.6cm}}{at a quarter} & \multicolumn{1}{>{\raggedleft\arraybackslash}b{1.6cm}}{at half} & \multicolumn{1}{>{\raggedleft\arraybackslash}b{2.1cm}}{at half of the unmarked windows} & \multicolumn{1}{>{\raggedleft\arraybackslash}b{2.7cm}@{}}{the most regular neuron: chimneys, windows} \\
\midrule
the study's threshold & 66 & 3 & 0 & 0 & 30\%, 4\% \\
1 unmarked cell in 1,000 & 1,058 & 376 & 75 & 0 & 80\%, 2\% \\
1 in 100 & 6,121 & 2,604 & 801 & 0 & 91\%, 10\% \\
1 in 10 & 17,728 & 13,846 & 7,637 & 830 & 100\%, 39\% \\
\bottomrule
\end{tabular}
\end{table}

At the usual threshold no neuron is at half of the chimneys. Lower the bar to one unmarked cell in a
thousand and 75 neurons are, none of them at half of the windows; the most regular of these has a cell above
the bar in 80\% of the chimneys and in 2\% of the windows. At one in a hundred the count is 801, at one in ten
7,637. Nothing marks one of these bars as the right one, and between them the count has no step (Figure~6). There are, then, neurons that answer at most chimneys, and the 38 chimney neurons of Section~4.1 are one stair of a staircase. What cannot be given is a set: the neurons of the chimney, as distinct from the others. Utility
poles and lamps give the same picture (79 and 4 neurons at half of the instances at one in a thousand, none
at the usual threshold).

\begin{figure}[t]
\centering
\includegraphics[width=\linewidth,height=0.78\textheight,keepaspectratio]{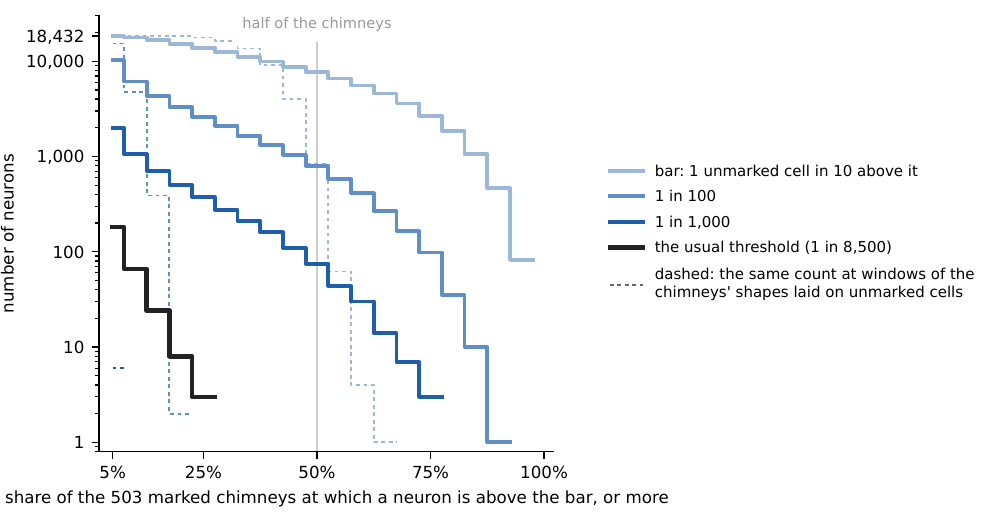}
\caption{\textbf{The count of an element's neurons is a function of the bar.} For four bars, the number of neurons of s2 whose largest value over a chimney's cells is above the bar at a given share of the 503 marked chimneys or more. Dashed: the same for 486 windows of the chimneys' shapes laid on unmarked cells. At the usual threshold (black) no neuron is at half of the chimneys; at the lower bars 75, 801 and 7,637 are. Between the bars the count has no step.}
\end{figure}

The same holds for an element that the census of Appendix~F found by itself, read with every neuron at every cell. For white-framed sash windows, at all 220 of the group's places, 13 neurons answer at half of them and none at all of them; the most regular answers at 83 in 100. At the seven places of Figure~7, drawn once at random, 524 different neurons answer, 1 at all seven and 359 at one only; over 500 such draws the median is 546, 0 and 400.5. Here a neuron answers at a place when its value within one cell reaches that of its 339th strongest image, the census's own bar, and the places were found by the census, through neurons. A group of this kind is a bundle: a small core that comes back, and a wide fringe that changes from place to place.

\begin{figure}[t]
\centering
\includegraphics[width=\linewidth,height=0.78\textheight,keepaspectratio]{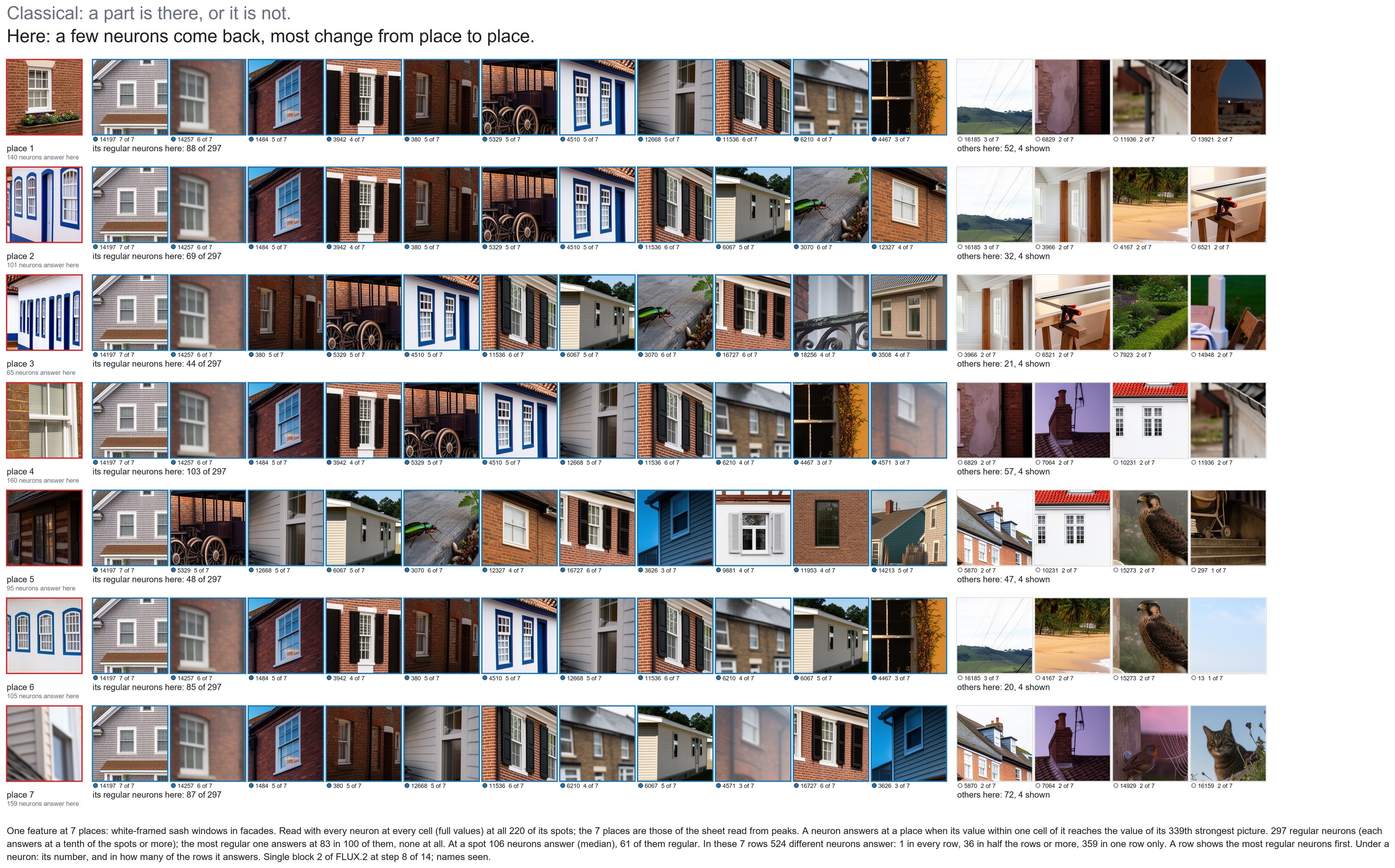}
\caption{\textbf{A group is a bundle: a few neurons come back, most change.} The census group ``white-framed sash windows in facades'' at seven of its 220 places, one row a place, read with every neuron at every cell; a neuron answers at a place when its value within one cell reaches that of its 339th strongest image. In each row the neurons that answer there, the group's regular neurons first (filled). The rows begin alike and then differ: 524 different neurons in the seven rows, 1 in all seven, 359 in one only. Over all 220 places 13 neurons answer at half of them and none at all of them.}
\end{figure}

\subsection{Any basis shows it}\label{any-basis-shows-it}

Is the count a property of neurons at all? We apply one rule to the 18,432 neurons and to 18,432 random unit
directions in the same space: a unit stands out at a token when it is above its own 99.9th percentile of
other tokens, so that chance gives 18.4 units per token in either basis. At a marked chimney cell 37 neurons
stand out at the median and 33 random directions; the unit that is best on one half of the places finds 41\%
of the chimney cells on the other half if it is a neuron and 29\% if it is a random direction. At the spots
of Section~4.1 the figures are 102 neurons and 69 random directions, 62\% and 55\%. Most of what a count of neurons at a chimney shows is therefore a property of the token: the block's activation is displaced so far there that it shows along any direction (Appendix~D shows that the size of the activation alone does not give the count). The neuron basis shows it more, and more so for other elements: at a
utility pole 41 neurons stand out against 18 random directions, at a lamp 41 against 12.

\subsection{One reading against another}\label{one-reading-against-another}

If the element is a profile, a reading that uses more of it should find more of it, up to a point. We compare five readings on the split of Section~7: whatever is chosen or fitted is chosen or fitted on the 238 images of other
places, and counted on all 3,674 chimney cells and 78,312 unmarked cells of the 40 test images (Table~4).

\begin{table}[!ht]
\caption{Five readings of the chimney on the same cells of 40 images that none of them saw.}
\vspace{4pt}
\centering
\small
\begin{tabular}{@{}>{\raggedright\arraybackslash}p{7.8cm}>{\raggedleft\arraybackslash}p{2.8cm}>{\raggedleft\arraybackslash}p{1.9cm}>{\raggedleft\arraybackslash}p{2.7cm}@{}}
\toprule
\multicolumn{1}{@{}>{\raggedright\arraybackslash}b{7.8cm}}{reading} & \multicolumn{1}{>{\raggedleft\arraybackslash}b{2.8cm}}{chimney cells found at 1 in 1,000} & \multicolumn{1}{>{\raggedleft\arraybackslash}b{1.9cm}}{at 1 in 100} & \multicolumn{1}{>{\raggedleft\arraybackslash}b{2.7cm}@{}}{chimneys of 132 with a cell found} \\
\midrule
best single neuron & 21\% & 37\% & 73\% \\
the best neuron on the test images themselves & 28\% & 54\% & 59\% \\
the chimney direction (the shift of Section~5.1, one vector) & 42\% & 66\% & 73\% \\
100 neurons, fitted & 41\% & 73\% & 68\% \\
best single feature of a dictionary (six dictionaries) & 34 to 50\% & 43 to 62\% & 72 to 77\% \\
\bottomrule
\end{tabular}
\end{table}

The direction, a hundred neurons fitted by logistic regression (Gurnee et al., 2023) and one dictionary
feature (Section~5.5) find the same share of the chimney cells, about twice what the best neuron finds; the
direction's AUC is 0.95. Counted by chimney and not by cell, the readings do not differ: about three
quarters of the chimneys have a cell found whichever is used, the single neuron included. A chimney has 28 cells on average, and one cell above the cut is enough: what the larger readings add to one neuron is how much of a chimney they cover. (Over twenty splits of all 307 images, with twelve cells kept per chimney, the
best neuron finds 44\% and a hundred fitted 61\%; Appendix~E.)

\subsection{A dictionary agrees by another route}\label{a-dictionary-agrees-by-another-route}

The instrument of the first account is a dictionary: directions learned so that every token's activation is a sparse sum of a few of them. If features were neurons, such a dictionary should put its directions on single neurons. We fitted TopK sparse autoencoders (Gao et al., 2024; 32 active latents a
token) on the output of s2 at step 8 from 938 images recorded at every cell, none of them among the 307 or
from their places: 9,216, 18,432 and 36,864 latents, two seeds each (Appendix~H). They explain 79 to 80\% of
the held-out variance. A latent counts as found again when the other seed has a decoder direction at cosine
0.7 or more; 3,180, 4,362 and 3,934 are.

The features this dictionary finds are spread over many neurons. A latent found again has a participation
ratio of 150 to 230 neurons (median); 68 to 82\% of them are spread over more than a hundred, and 1 to 3 in a
hundred lie on one neuron. Half of a feature's decoder direction lies on 101 to 141 neurons at the median, which places it beside the elements of Table~2 (Figure~5b). The neurons are not arbitrary axes either: after
a random rotation of the 18,432 axes no latent lies on one axis and the median participation ratio is 6,145;
random directions drawn with the neurons' unequal variances give 435. The latents are about twice as concentrated as that, and some are single neurons, which no random direction is. The neurons are a basis that is privileged and not aligned, which is what Section~5.3 found by counting.

Read at the marked chimneys, which no dictionary saw, the best feature of each dictionary is among a token's
32 active latents at a cell of 84 to 97\% of all 503 chimneys and at 0.1 to 0.2\% of unmarked cells in the two
smaller sizes. Its direction has 0.4 to 1.2\% of its squared length on the 38 neurons of Section~4.1 and
stands at cosine 0.34 to 0.49 to the chimney direction; in five of the six dictionaries its largest weight
is on a neuron that falls. The chimney is not one latent: 8 to 15 latents of a dictionary each find a cell in
half of the test chimneys. The number of features, finally, is a lower bound and no more. Fitted on half of the
images the 18,432 dictionary finds 1,152 latents again, on all of them 4,362; the larger dictionaries
explain no more and leave more latents unused. Whether the block holds more features than neurons cannot be
read from this data.

\section{Two sides}\label{two-sides}

The MLP of this model has a signed output, and the shift of Section~5.1 uses both signs. 51\% of the
chimney's shift is carried by neurons whose mean is lower at chimney cells than at unmarked cells (95\%
interval over places 49\% to 53\%). Of the 65 neurons that hold half of the shift, 38 rise and 27 fall, and the
three largest single shares belong to falling neurons. This is not a matter of neurons going quiet: 89\% of the falling part comes from neurons whose mean at a chimney cell is below zero, neurons that write a negative value into the stream where a chimney is.

The other elements have a falling side as well, smaller in the block's units (Table~2: 39\% for the utility
pole, 34\% for the dormer) and nearly half for all five once each neuron is taken in units of its spread (45\% to
49\%).

A falling neuron reads the element about as well as a rising one. At the spots of Section~4.1, the best neuron
that falls, chosen on one half of the places, finds 68\% of the chimney tokens on the other half, and the
best that rises 62\%. At the marked chimneys the two find 37\% and 41\% of the cells; in blocks s0 and s1 the
best single unit is a neuron that falls (49\% and 52\% against 26\% and 38\%; Appendix~E). Under the rule of
Section~5.3 on the low side, 88 neurons fall below their 0.1th percentile at a chimney token, against 58
random directions.

The consequence for method is direct: the common tables for reading neurons, a neuron's strongest images and its peak per image, keep maxima only. For this element they see half of what the block writes, and they would never show its three largest neurons. What the falling neurons respond to on their positive side we
have looked at and not counted, so we say nothing about it here.

\section{Read, not needed}\label{read-not-needed}

Every count so far says where activations are large. Is what answers at a chimney needed for a chimney to be drawn? To ask, we changed the output of the block while the image was generated.

\textbf{What was taken out.} Forty of the 307 images are test images: images of the corpus with a marked chimney,
none of them an image of the spots of Section~4.1, one per place (132 chimneys, 3,674 cells). From the 238
marked images of other places we fixed, before any image was changed: the best single neuron of Section~5.4;
the 38 neurons of Section~4.1; the hundred neurons of Section~5.4; and the chimney direction, the unit
difference of means of Section~5.1 taken on these 238 images.

\textbf{The edit.} At the MLP output of s2, at the image tokens, at each of the 14 steps, each image by itself.
Listed neurons are set to their mean over the image's 2,304 tokens. For the direction, each token's part
along it is set to the image's mean part and everything across it is left. Two controls of the same size:
three draws of 38 other neurons, each close to one of the 38 in its spread over unmarked cells; and three
random directions along which every token is moved exactly as far as the chimney direction moves it, token
by token and step by step. With the unchanged pass that makes 11 versions of 40 images. The unchanged pass
reproduced the earlier capture bit for bit. The size of an edit at a token is the norm of what it changes:
at a chimney cell the direction's edit takes away about 30\% of the norm by which the token's activation
differs from the mean, the 38 neurons about 4\% (Appendix~G).

\textbf{Read blind.} Twenty readers of the kind of Section~3.3, with the same brief, marked the five elements in
all 440 images. Each image had a name that says nothing; a reader had 22 images of 22 different scenes, two
from every version, so that no reader saw a scene twice and every reader saw every version. A chimney marked
earlier in the unchanged image counts as marked again when the new marks come within one cell of it. The
count was made twice by separate code, with the same result (Figure~8, Table~5).

\begin{figure}[t]
\centering
\includegraphics[width=\linewidth,height=0.78\textheight,keepaspectratio]{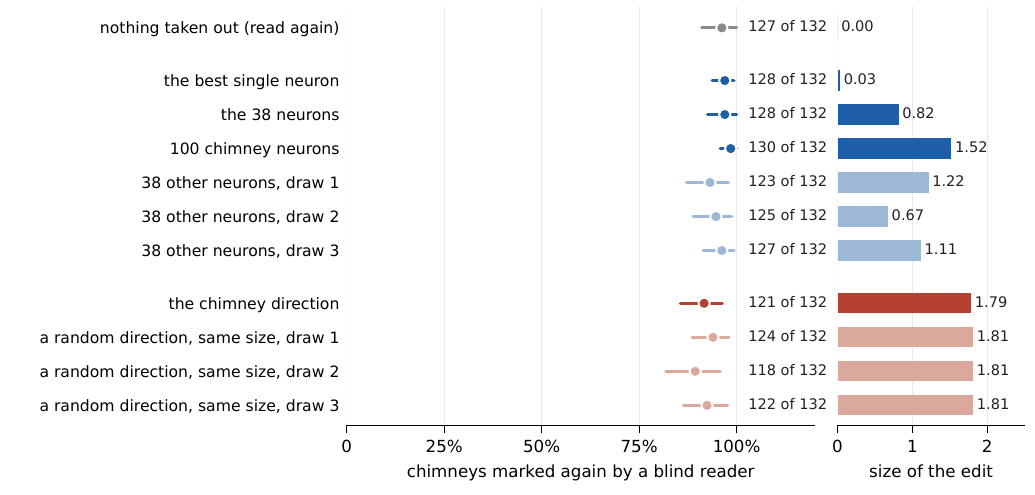}
\caption{\textbf{Taken out, the chimney stays.} Left: of the 132 chimneys marked in the 40 unchanged test images, the share a blind reader marks again in each version, with the 95\% interval over images. Right: the size of each edit at a token (median norm of what it changes).}
\end{figure}

\begin{table}[!ht]
\caption{The chimney stays. Of the 132 chimneys marked in the unchanged test images, the number a blind reader marks again in each version.}
\vspace{4pt}
\centering
\small
\begin{tabular}{@{}>{\raggedright\arraybackslash}p{7.0cm}>{\raggedleft\arraybackslash}p{4.6cm}>{\raggedleft\arraybackslash}p{4.0cm}@{}}
\toprule
\multicolumn{1}{@{}>{\raggedright\arraybackslash}b{7.0cm}}{taken out} & \multicolumn{1}{>{\raggedleft\arraybackslash}b{4.6cm}}{chimneys marked again, of 132} & \multicolumn{1}{>{\raggedleft\arraybackslash}b{4.0cm}@{}}{95\% interval over images} \\
\midrule
nothing (read again) & 127 & 91 to 100\% \\
the best single neuron & 128 & 94 to 99\% \\
the 38 neurons & 128 & 93 to 100\% \\
38 other neurons, three draws & 123, 125, 127 & 87 to 99\% \\
100 chimney neurons & 130 & 96 to 100\% \\
the chimney direction & 121 & 86 to 96\% \\
a random direction of the same size, three draws & 124, 118, 122 & 82 to 98\% \\
\bottomrule
\end{tabular}
\end{table}

\textbf{The chimney stays.} The readers marked 127 of the 132 chimneys again in the unchanged images, which is
their own repeatability. With the 38 neurons out they marked 128, with a hundred neurons out 130, with the
direction out 121, and 124, 118 and 122 with a random direction of the same size. In the fair pairs nothing
differs: the 38 neurons against the three draws of other neurons leave fewer chimneys in 0, 1 and 0 images
and more in 3, 3 and 1; the direction against the three random directions leaves fewer in 6, 4 and 5 images
and more in 3, 4 and 2 (sign tests, p 0.25 to 1). Measured by pixels without anyone looking, the fair pairs
do not differ either (Appendix~G). The larger edits cost a few of the 29 smallest chimneys whichever way
they point: 23 are marked again with the direction out, 24, 18 and 19 with random directions, 24 unchanged.

In this block the neurons that answer at chimneys, and the direction their answers share, are not needed for
the chimney: with them held at the image's mean in every step, the image has its chimneys as often as when
anything else of that size is held. The counts of this paper are readings, not causes, and where the chimney is decided we cannot say. The edit touches one of 56 blocks and only the output of its MLP; the stream that
enters the block already tells chimney tokens apart, the attention of the same block is untouched, and 45
single-stream blocks follow. It sets values to the image's mean and not to zero, it was made for one element
on 40 images, and a reader's mark says that a chimney is there, not that it is the same chimney.

\section{Discussion}\label{discussion}

\textbf{A third position.} The two accounts of the Introduction, superposition and the reading of neurons as units with one job, each predict something that this study finds. A neuron read at its top is
clean, as the second account says: where it exceeds its threshold, the thing is there. The thing is nonetheless found by combination, as the first account says: no neuron answers at half of the chimneys, and a direction
reads twice the cells that the best neuron reads. Yet the element is neither of the objects the accounts argue about. It is not a neuron, and it is not an atom of a dictionary either, a thing with members and non-members: its shift has a concentrated core of a few dozen neurons, about half of them falling, and a
tail without an end; a count of its neurons is a function of the bar; one direction, a hundred neurons and a
dictionary feature read it equally well and differ from each other (the feature stands at cosine 0.34 to 0.49
to the direction). The measured object is a graded profile, nearer to the neurons than to arbitrary axes, of which every method takes a reading. This is superposition in the sense of features that are not neurons.
Its other sense, more features than neurons, is not shown here: our count of dictionary features is bounded
by the data.

\textbf{For method.} Each common habit of reading neurons hides a part of this: starting from a neuron's strongest
images hides the chimneys it missed; a fixed threshold turns a profile into a number; tables of maxima hide the
falling half; counting neurons without a random basis credits them with what belongs to the token. A reading,
finally, is not a cause (Section~7).

\section{Building elements, read from a model}\label{building-elements-read-from-a-model}

A building element, the unit in which architecture has described buildings since its treatises, is not a unit of this block. The model has the element: it draws one where one is asked for, and the block's activation tells the element's tokens from others. Yet it holds the element as a shift among all of its neurons, with a shape and no boundary, about half of it written in the negative. In the terms of parts and wholes, the element is a part that can be pointed at in the image and has no boundary in the block.

Architectural composition has mostly been taught as deduction: from a rule to the parts, from a type, an axis or a module to the window that takes its place. Three expectations follow from it: one place holds one part; a part is there, or it is not; a part belongs to one whole. What this block holds was not deduced. It was induced from the cases, as what many pictures have had in common, and each of the three expectations meets its opposite in the figures of this paper. At one window of a house front 94 neurons answer (Figure~1a): one place holds many things, the superposition of Section~8 seen at a single place. A census group of white-framed sash windows has a small core that comes back and a wide fringe that changes from place to place (Figure~7): a part is a bundle. One neuron at that window answers elsewhere to palm crowns and to cats at walls (Figure~1b), and a neuron of the feature map answers both to tiled roofs and to steam rising from kettles (Figure~10): a part belongs to several wholes. Seen whole, a courtyard is a field of such groups, held by neurons that several groups share (Figure~9): of the 84 neurons drawn there, 44 carry a second group of the same sheet.

\begin{figure}[t]
\centering
\includegraphics[width=\linewidth,height=0.78\textheight,keepaspectratio]{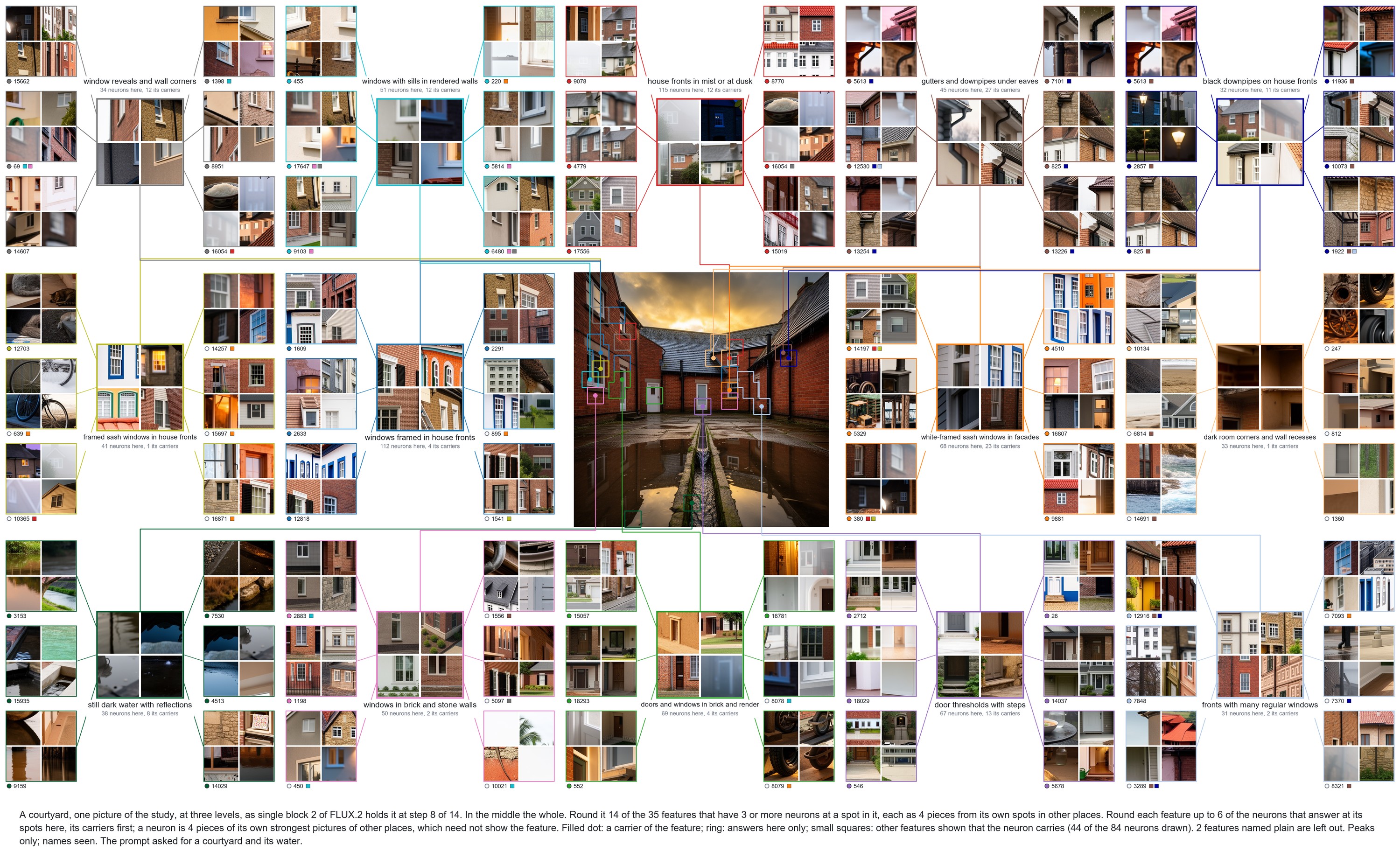}
\caption{\textbf{A courtyard as groups made of neurons.} One image drawn from a written prompt in the middle, never a source of pieces. Round it 14 of the 35 census groups that have three or more neurons at a spot in it, each tied to its strongest spot there; round each group six of its neurons, its regular neurons first (filled dot: answers at a tenth of the group's places), each shown by four pieces of its strongest images of other places. 44 of the 84 neurons drawn carry a second group of the sheet (small squares). Read from peaks; names by eye.}
\end{figure}

None of this is accident. A group's most regular neuron answers at 83 in 100 of its places; two of its places share 16 neurons at the median, two spots of other groups in the same pictures none (Figure~7). The order is regular without a rule. A type, read this way, is not where composition starts but where it stops: the grain at which a distinction no longer branches. This paper does not test that thesis; it measures the parts from which it would have to be built.

For architects and designers who work with such models, three consequences follow. The first concerns method: an element can be marked in the image by someone who sees nothing of the model, and then counted against controls, so that architecture's own vocabulary is tested on the model instead of assumed in it. The second concerns control: the chimney stayed when its neurons, a hundred neurons or its direction were held still in every step of drawing (Section~7). A design tool that switches a unit switches a reading, not the element; what decides the element lies in the whole pass, and for the designer still in the prompt and the drawing. The third concerns reading: the model's kinds are not ours. What a palm crown, a cat and a sash window share for one neuron we cannot name. Sheets and explorers such as Figures~9 and 10 show what a model takes as given, which is the condition for designing with it critically rather than through it.

\begin{figure}[t]
\centering
\includegraphics[width=\linewidth,height=0.78\textheight,keepaspectratio]{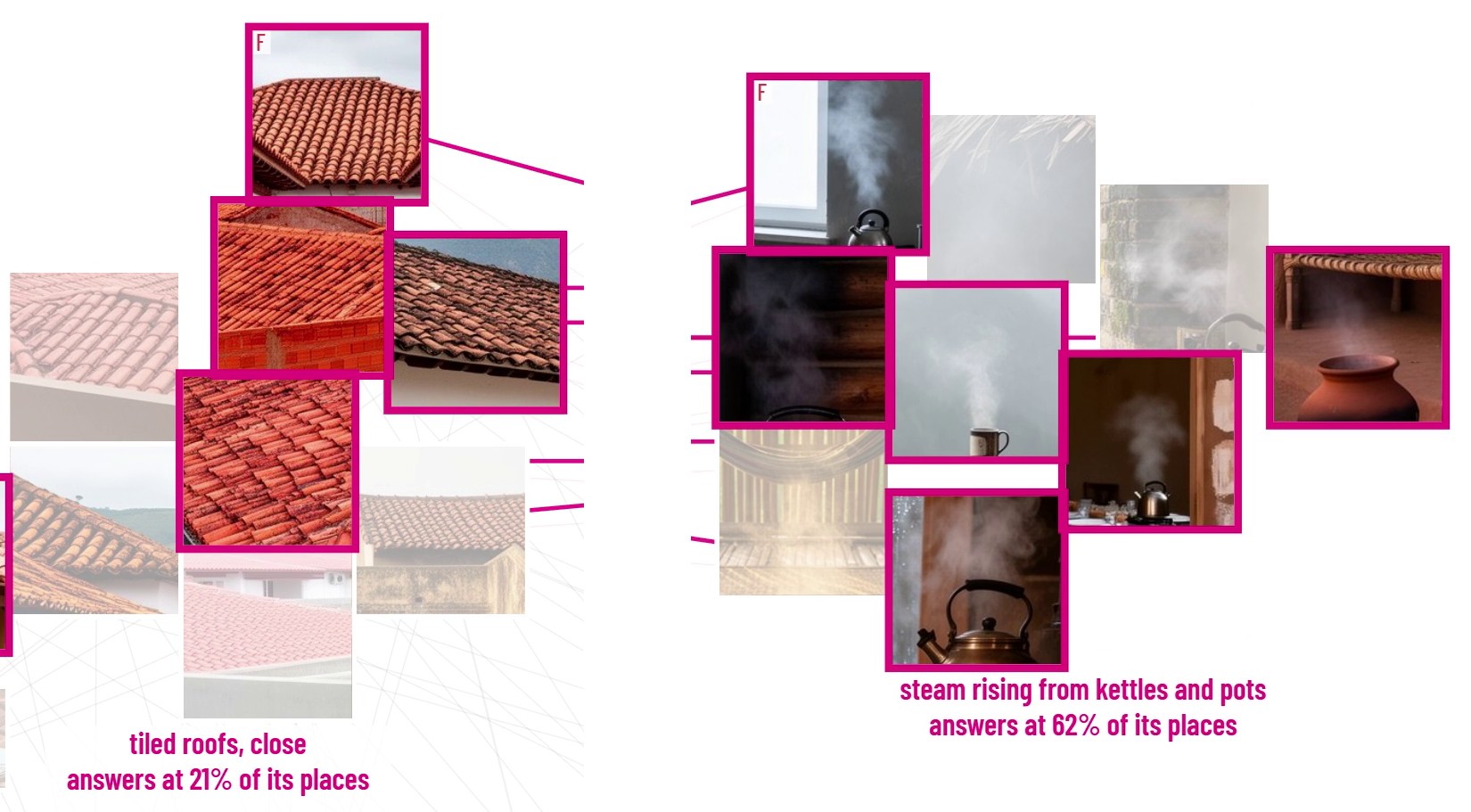}
\caption{\textbf{One neuron, two themes.} Neuron 337 of s2 in an explorer of the census groups (one frame of its demonstration, cut to the two themes). Left: tiled roofs seen close; right: steam rising from kettles and pots; framed: images where neuron 337 answers. Read with every neuron at every cell in the 714 images that have such a capture, it answers at 21\% of 57 places of the one and at 62\% of 78 places of the other, and at 0.2\% of the places of groups it does not carry. The places are few and not drawn at random, and random directions were not tested: a sign of superposition, not a proof.}
\end{figure}

The sheets of this section read a census of co-activation groups (Appendix~F), mostly from peaks, with names given by eye; they show, and count only where a number is given. We offer the section as a reading of one block, not as a result about the model.

\section{Limitations}\label{limitations}

\begin{itemize}
\tightlist
\item
  One model with 4-bit weights, one element counted in full (the chimney; utility poles and lamps in part),
  one block of 56, chosen where the count from neurons is high, at one denoising step of 14. Appendix~E adds
  the last step and two more blocks for the chimney.
\item
  The marks are a model's: one reader per image, rectangles of cells, checked against the author on 25
  images for chimneys only. The 307 images were chosen by words that name the element.
\item
  The threshold of Section~4 is a quantile of a screened corpus; Section~5 was written to be free of it.
\item
  The profile of Section~5.1 is in the units of the block's output, in which a few neurons write with large
  values; in units of each neuron's spread the element is far less concentrated, and both are given.
\item
  The readings of Sections~5.3 to 5.5 are one run each on one split or one draw of random directions; the
  dictionaries are fitted on 850 images and limited by them.
\item
  One intervention, at the MLP output of one block; it removes nothing and does not say where the element is
  decided. The dictionary's chimney features were not taken out.
\item
  Names of features in the figures are given by eye and are labels only. The sheets of Figures~1, 3, 7, 9 and 10 read a census of
  co-activation groups, mostly from peaks, which undercounts; they show, and count only where a number is given.
\end{itemize}

\section*{Broader impact}\label{broader-impact}
\addcontentsline{toc}{section}{Broader impact}

The study reads a public image generator on a public corpus of generated images of places. No image with a
motif that can be read as religious, political, racial or gendered was used as an example or in a count, and
no person is shown. We see no specific risk of harm in the findings.

\section*{Reproducibility}\label{reproducibility}
\addcontentsline{toc}{section}{Reproducibility}

The images are public (Koehler, 2026). The hooks and the analysis scripts with their planted tests are in the code repository named below; the tables behind every number, the marks and the lists of excluded images go to the reviewers of the journal and will be released with the published paper; captures
too large for it (the grids are 157 GB) will be made available on request and, where hosting allows, with
the published paper. The code is at \url{https://github.com/punktiert/latent-earth-one-block}; the tables of the census and the explorers of this block are at \url{https://huggingface.co/datasets/Punktiert/Latent-Earth-Microscope} (\url{https://doi.org/10.57967/hf/12446}) and \url{https://huggingface.co/spaces/Punktiert/latent-earth-feature-map}.

\section*{References}\label{references}
\addcontentsline{toc}{section}{References}

\begin{list}{}{\setlength{\leftmargin}{1.5em}\setlength{\itemindent}{-1.5em}\setlength{\itemsep}{3pt}\setlength{\parsep}{0pt}}
\item
  Bau, D., Zhou, B., Khosla, A., Oliva, A., Torralba, A. (2017). Network Dissection: Quantifying
  Interpretability of Deep Visual Representations. arXiv:1704.05796.
\item
  Bau, D., Zhu, J.-Y., Strobelt, H., Zhou, B., Tenenbaum, J. B., Freeman, W. T., Torralba, A. (2018). GAN
  Dissection: Visualizing and Understanding Generative Adversarial Networks. arXiv:1811.10597.
\item
  Black Forest Labs (2025). FLUX.2 {[}dev{]}. Model card, \url{https://huggingface.co/black-forest-labs/FLUX.2-dev}.
\item
  Bricken, T., Templeton, A., Batson, J., et al.~(2023). Towards Monosemanticity: Decomposing Language Models
  With Dictionary Learning. Transformer Circuits Thread.
\item
  Cammarata, N. (2026). Neural Networks Are Already Clean. Essay, Goodfire, \url{https://already-clean.goodfire.com}.
\item
  Carter, S., Armstrong, Z., Schubert, L., Johnson, I., Olah, C. (2019). Exploring Neural Networks with
  Activation Atlases. Distill. doi:10.23915/distill.00015.
\item
  Colin, J., Goetschalckx, L., Fel, T., Boutin, V., Serre, T., Oliver, N. (2024). Choosing the right basis for
  interpretability: Psychophysical comparison between neuron-based and dictionary-based representations.
  arXiv:2411.03993.
\item
  Cunningham, H., Ewart, A., Riggs, L., Huben, R., Sharkey, L. (2023). Sparse Autoencoders Find Highly
  Interpretable Features in Language Models. arXiv:2309.08600.
\item
  Darcet, T., Oquab, M., Mairal, J., Bojanowski, P. (2023). Vision Transformers Need Registers.
  arXiv:2309.16588.
\item
  Doersch, C., Singh, S., Gupta, A., Sivic, J., Efros, A. A. (2012). What makes Paris look like Paris? ACM
  Transactions on Graphics 31(4), 101. doi:10.1145/2185520.2185597.
\item
  Elhage, N., Hume, T., Olsson, C., et al.~(2022). Toy Models of Superposition. arXiv:2209.10652.
\item
  Gandelsman, Y., Efros, A. A., Steinhardt, J. (2024). Interpreting the Second-Order Effects of Neurons in
  CLIP. arXiv:2406.04341.
\item
  Gao, L., Dupré la Tour, T., Tillman, H., et al.~(2024). Scaling and evaluating sparse autoencoders.
  arXiv:2406.04093.
\item
  Gorton, L. (2024). The Missing Curve Detectors of InceptionV1: Applying Sparse Autoencoders to InceptionV1
  Early Vision. arXiv:2406.03662.
\item
  Gurnee, W., Nanda, N., Pauly, M., Harvey, K., Troitskii, D., Bertsimas, D. (2023). Finding Neurons in a
  Haystack: Case Studies with Sparse Probing. arXiv:2305.01610.
\item
  Helbling, A., Meral, T. H. S., Hoover, B., Yanardag, P., Chau, D. H. (2025). ConceptAttention: Diffusion
  Transformers Learn Highly Interpretable Features. arXiv:2502.04320.
\item
  Hernandez, E., Schwettmann, S., Bau, D., Bagashvili, T., Torralba, A., Andreas, J. (2022). Natural Language
  Descriptions of Deep Visual Features. arXiv:2201.11114.
\item
  Hintersdorf, D., Struppek, L., Kersting, K., Dziedzic, A., Boenisch, F. (2024). Finding NeMo: Localizing
  Neurons Responsible For Memorization in Diffusion Models. arXiv:2406.02366.
\item
  Huang, V. S.-J., Zhuo, L., Xin, Y., et al.~(2025). TIDE: Temporal-Aware Sparse Autoencoders for
  Interpretable Diffusion Transformers in Image Generation. arXiv:2503.07050.
\item
  Jiang, N., Dravid, A., Efros, A., Gandelsman, Y. (2025). Vision Transformers Don't Need Trained Registers.
  arXiv:2506.08010.
\item
  Koehler, D. (2026). Latent Earth: An Atlas of Architecture in Flux.2 {[}Data set{]}. Hugging Face.
  doi:10.57967/hf/10090.
\item
  Liu, Z., Feng, R., Zhu, K., et al.~(2023). Cones: Concept Neurons in Diffusion Models for Customized
  Generation. arXiv:2303.05125.
\item
  Mazur, A., Konovalova, N., Alanov, A. (2026). DifFRACT: Diffusion Feature Reconstruction and Attribution
  for Circuit Tracing. arXiv:2606.15796.
\item
  Oikarinen, T., Weng, T.-W. (2022). CLIP-Dissect: Automatic Description of Neuron Representations in Deep
  Vision Networks. arXiv:2204.10965.
\item
  Olah, C., Mordvintsev, A., Schubert, L. (2017). Feature Visualization. Distill. doi:10.23915/distill.00007.
\item
  Olah, C., Cammarata, N., Schubert, L., Goh, G., Petrov, M., Carter, S. (2020). Zoom In: An Introduction to
  Circuits. Distill. doi:10.23915/distill.00024.001.
\item
  Scherlis, A., Sachan, K., Jermyn, A. S., Benton, J., Shlegeris, B. (2022). Polysemanticity and Capacity in
  Neural Networks. arXiv:2210.01892.
\item
  Shabalin, S., Panda, A., Kharlapenko, D., Ali, A. R., Hao, Y., Conmy, A. (2025). Interpreting Large
  Text-to-Image Diffusion Models with Dictionary Learning. arXiv:2505.24360.
\item
  Shazeer, N. (2020). GLU Variants Improve Transformer. arXiv:2002.05202.
\item
  Starodubcev, N., Sudakov, I., Drobyshevskiy, I., Babenko, A., Baranchuk, D. (2026). Registers Matter for
  Pixel-Space Diffusion Transformers. arXiv:2605.16147.
\item
  Surkov, V., Wendler, C., Mari, A., Terekhov, M., Deschenaux, J., West, R., Gulcehre, C., Bau, D. (2024).
  One-Step is Enough: Sparse Autoencoders for Text-to-Image Diffusion Models (first version: Unpacking SDXL Turbo). arXiv:2410.22366.
\item
  Tigges, C., Kowal, M., McGrath, T., Lewis, O., Cammarata, N. (2026). Neurons as an Interpretable Basis.
  Goodfire research article, \url{https://www.goodfire.com/research/neurons-as-an-interpretable-basis}.
\item
  Tinaz, B., Fabian, Z., Soltanolkotabi, M. (2025). Emergence and Evolution of Interpretable Concepts in
  Diffusion Models. arXiv:2504.15473.
\item
  Wu, X., Wang, Y., Fu, T.-J., Chen, L.-C., Gan, Z., Wei, C. (2026). Taming Outlier Tokens in Diffusion
  Transformers. arXiv:2605.05206.
\item
  Xu, X., Zhang, J., Hu, L., Hase, P., Wang, H. (2026). D-Scope: Decomposing and Steering Diffusion
  Transformers with Sparse Autoencoders. arXiv:2609.39625.
\end{list}

\appendix

\section{Choosing the block}\label{choosing-the-block}

We followed one seed through all 56 blocks. The seed is a neuron of s0 whose 160 strongest allowed images
give 160 spots; by eye, the 130 of them that are not among the points of Appendix~C are about a third
chimney stacks, then brick cornices and corners. For every block we count the neurons that exceed their
threshold at 5\% or more of these spots (from peaks), with two controls (the spot moved by half the image; the
same tokens in other images) under which no neuron of any block reaches more than 3 of 160 spots. The count
is 0 to 6 neurons a block in d0 to d7, then 12, 22 and 21 in s0, s1 and s2, then 0 to 2 in s3 to s10, 7 and 6
in s11 and s12, and 0 to 3 in every later block. The gap from s3 to s10 coincides with something that is not
about chimneys: in these eight blocks half of a block's neurons have their peak on 31 to 92 of the 2,304
tokens of an image, against 185 to 594 tokens elsewhere, so that a count from peaks cannot be trusted there.
We read s2, the last block before this effect. The block was chosen where the count is high: in the one image
read at every token through all blocks, about 37 neurons exceed their threshold at its chimney in s0 to s2
and 9 to 12 in the other blocks. What follows describes three blocks of 56 at their best; Appendix~E repeats its count in s0 and s1.

Figure~11 draws the count block by block.

\begin{figure}[t]
\centering
\includegraphics[width=\linewidth,height=0.78\textheight,keepaspectratio]{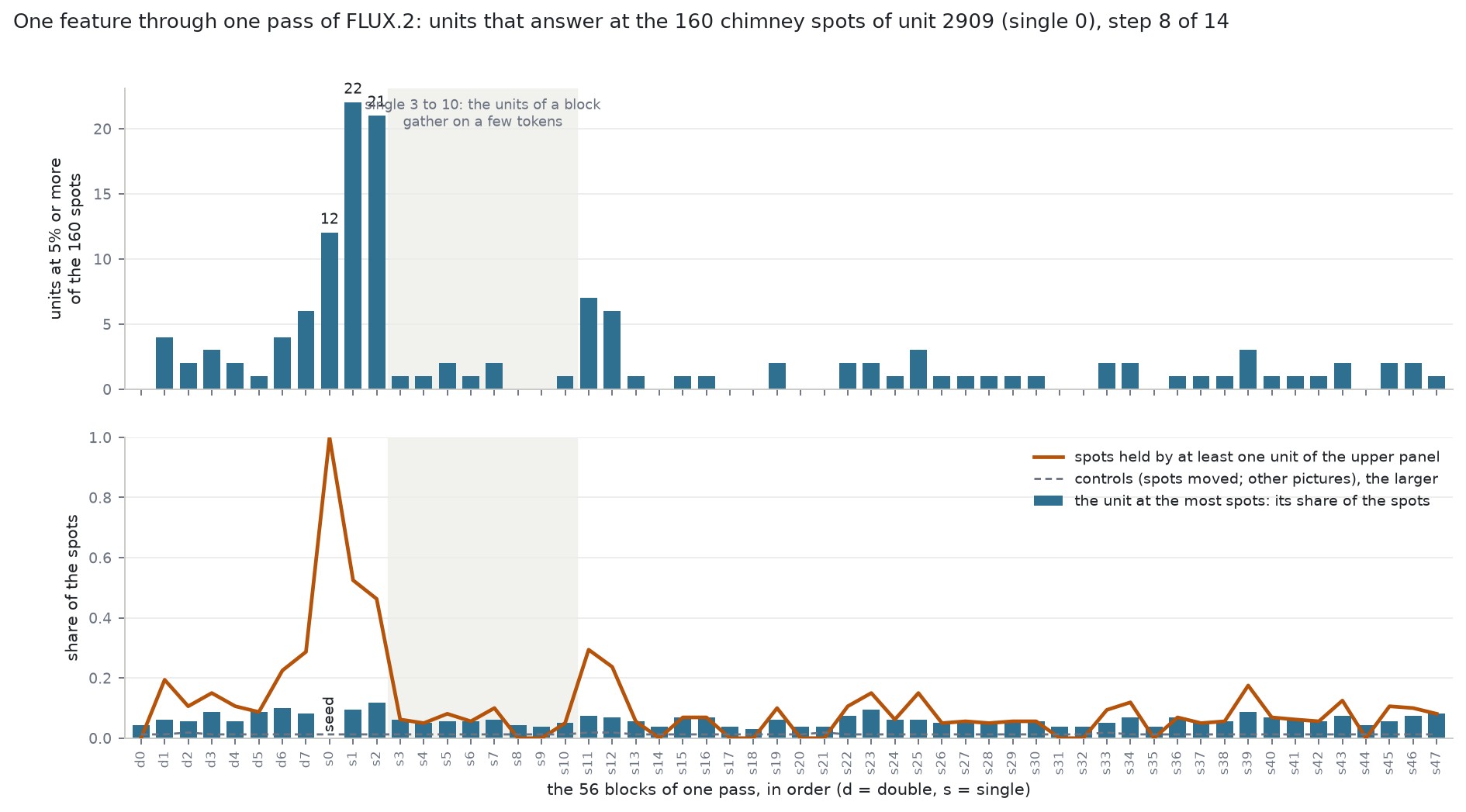}
\caption{\textbf{The chimney through the 56 blocks.} Above: for each block, the neurons at 5\% or more of the 160 chimney spots of the seed neuron of s0, from peaks. Below: the share of the spots held by at least one of those neurons, the larger of the two controls (spots moved; other images) and the share held by the best single neuron. Grey: s3 to s10, where a block's neurons gather on a few tokens. The chart calls neurons units.}
\end{figure}

An earlier test at the level of whole images (blocks d2, d7, s23, s47; activations averaged over the tokens) found neurons hardly readable by the caption words of their strongest places: 7.7\% pass in the best
block against 4.6\% of random directions, with several blocks level with random directions, while a sparse
autoencoder on the residual stream, fitted on the whole corpus, passes at 19.9\% against 4.9\%. Activations
along neurons are nevertheless heavier-tailed than along random directions (kurtosis 1.1 to 2.8 against 0.3
to 0.5).

\section{Images that count; the threshold}\label{images-that-count-the-threshold}

\subsection{Images that count}\label{images-that-count}

The corpus contains places of worship, flags, monuments, lettering and people. No image with a motif that can
be read as religious, political, racial or gendered is used as an example. A first screen removed 4,331 of
the 10,000 images by their captions: captions with words for such motifs or for hardship, with the other
images of those places; 400 images whose caption names no architecture; and the 1,999 images without a
caption, the fifth image of nearly every place. A second screen by eye removed 106 more, with the other
images of their places. The 5,337 images that remain are the universe of the counts at the neurons' own spots (Appendices~A, C and D); later screens by eye remove images from the figures only, and those images stay in the counts.
The whole-image test of Appendix~A uses all 10,000 images; the sixty groups of Appendix~C and Appendix~F
use the larger universes named there; Appendix~E uses the 307 images of the outside marking.

The screen is a property of the study and it bears on the result. In a first run on all 10,000 images, 178
of the 300 spots of our seed neuron lay in images flagged by their captions, most of them as religious: the
neurons studied here are neurons whose strongest images were in part removed, and with a threshold set by rank (below) the images that take their place are weaker.

\subsection{Threshold, spot, point}\label{threshold-spot-point}

A neuron \textbf{exceeds its threshold} in an image when the image is among its 160 strongest of the 5,337, by its
peak; the 160th value is the threshold. The rule is a quantile, and three things follow from it by
arithmetic: every neuron has 160 such images whatever it responds to; a neuron can exceed its threshold at no
more than 160 of the images of a thing; and the mean number of neurons above threshold per image is 18,432 \(\times\)
160 / 5,337 = 553 in every block. Thresholds of s2 range from 0.016 to 19.97. A \textbf{spot} is an image and a
token. In the points capture a neuron is counted at a spot either at the token itself or within one token in
each direction (nine tokens); both are given. Only positive values enter these counts; Appendix~D and Section~6 read the negative side.

\section{At the neurons' own spots}\label{at-the-neurons-own-spots}

\subsection{Neurons at the spots of one element}\label{neurons-at-the-spots-of-one-element}

The spots are constructed below (C.2) from three neurons of s2: 209 spots in 157 images of 60 places which
the sorting of those neurons' images sets apart and which, by eye, show chimney stacks. They were found
through neurons, and through neurons that respond together; Section~8 returns to this.

At the token of such a spot a median of 15 neurons exceed their threshold (quartiles 9 to 25); within one
token, 41 (28 to 61). At the 29,504 other tokens of the 461 captured images the median is 0 and the mean 1.5.
Over the 209 spots, counted within one token, 204 neurons exceed their threshold at 5\% or more of them, 125
at a tenth, 38 at a quarter and 5 at half or more. For the three neurons' other groups the
medians at the token are 2 (parapet corners, 125 spots), 8.5 (brick fronts, 58) and 10 (utility poles, 43).

The same count from peaks gives 130, 56, 2 and 1 neurons at the four levels and 24 within one token of a
spot. At the quarter line peaks lose most: 2 neurons against 38. A neuron that exceeds its threshold at a
chimney has its single peak there only if nothing else in the image draws it more. For this element a table
of peaks, the affordable table for a million neurons per step, undercounts how many neurons respond together,
and we read the census with that in mind.

Sixty co-activation groups say the same. From a census of all three image sets (6,874 images; 676 groups
found again; Appendix~F) we took the 30 groups that share neurons with the most other groups and 30 drawn at
random from the middle third of that ranking, and captured every neuron of s2 at every token of four spots
per group (233 images). By full values more neurons exceed their threshold within one token of a spot than
by peaks in every group (median ratio 1.35, at least 1.05), and the order of the groups is the same (rank
correlation 0.97). The top groups have 65 neurons at a spot by peaks and 85 by full values, the middle
groups 14 and 22. The four spots are those at which most neurons respond by peaks, not a sample of a
group's spots, and the control of Appendix~D has not yet been applied to these groups.

Figure~3 shows chimney spots with 16 of these neurons and their other strongest images, read from peaks. Figure~12 lays two of the 16 out as axes: 364 pieces of the 2,527 images that may be shown, in the order of the neuron's strongest value in each, weakest at the left; 70 and 90 of the pieces are at or above threshold. Seen and not counted, the pieces pass from sky and distant roofs to chimneys without a break at the threshold: a neuron's answer has no edge either.

\begin{figure}[p]
\centering
\includegraphics[width=\linewidth,height=0.78\textheight,keepaspectratio]{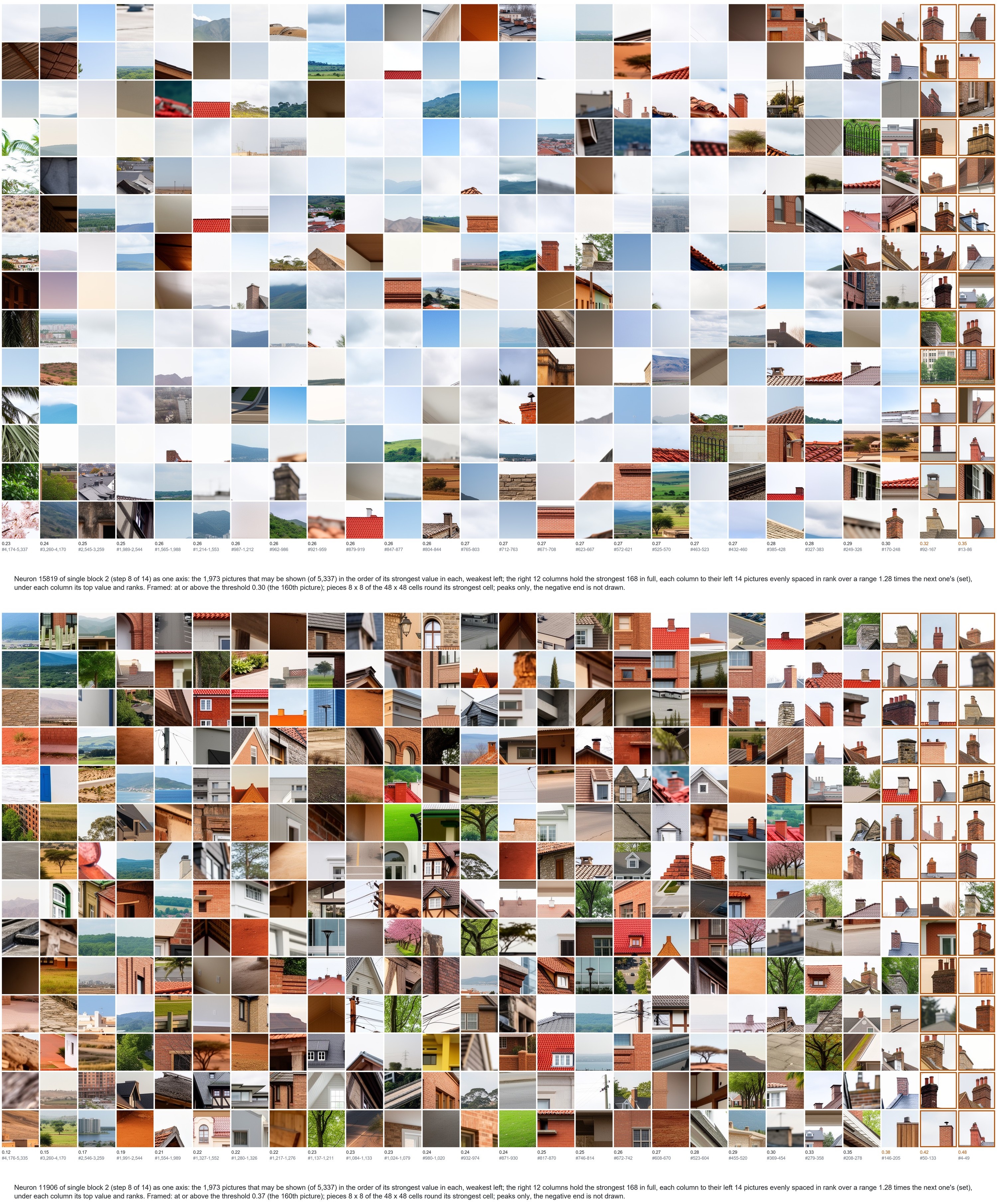}
\caption{\textbf{Two chimney neurons as axes.} (a) Neuron 15819 and (b) neuron 11906 of s2: 364 pieces of the 2,527 images that may be shown, in the order of the neuron's strongest value in each image, weakest at the left; the right columns hold its strongest images in full; framed: at or above its threshold (its 160th image), 70 and 90 pieces. Read from peaks; the negative end is not drawn.}
\end{figure}

\subsection{Three neurons, one element}\label{three-neurons-one-element}

Three neurons of s2 (11028, 15819 and 3947) were taken apart first; the second and third are among the eight
neurons that most often respond together with the first at its chimney images, so the triple was chosen for
what it shows. The 160 strongest images of each were sorted into four groups by which other neurons respond
at the same token. The sorting uses activations only; groups that show the same thing were merged by eye, and
the names are ours. Chimney stacks are 35, 102 and 117 of the three neurons' 160 strongest images; the rest
are parapet corners and flat-roof edges (11028), brick fronts with columns (15819), utility poles and striped
roofs (3947). Together the neurons give 435 points: 209 in a chimney group, 226 in another.

Measured at the point, two or three of the three neurons exceed their thresholds at 87 points (two at 66,
three at 21), all of them in a chimney group, and at none of the 226 points of the other groups (Figure~13).
The capture decided 141 cases in which a neuron exceeded its threshold in the image with its peak elsewhere:
at 63 of them it does so at the point as well, all in chimney groups. The sorting did not use those cases.
For the other groups only 7 cases were open, so the zero there rests mostly on the peaks.

By value: at chimney points that are not among a neuron's own 160 strongest images, the three neurons stand
at 0.45, 0.87 and 0.80 of their thresholds (medians), and at half the threshold or more in 45\%, 94\% and 84\%
of the points; at the other tokens of the captured images they stand at 0.03, 0.04 and \(-0.05\). The pairs
share more than the chimney: neuron 15819 stands at 0.61 of its threshold on the utility poles of 3947 and
at 0.22 on the parapet corners of 11028, never above the threshold. Neuron 11028 is at 0.04 on the other two
neurons' other points, as at any token.

\begin{figure}[t]
\centering
\includegraphics[width=\linewidth,height=0.78\textheight,keepaspectratio]{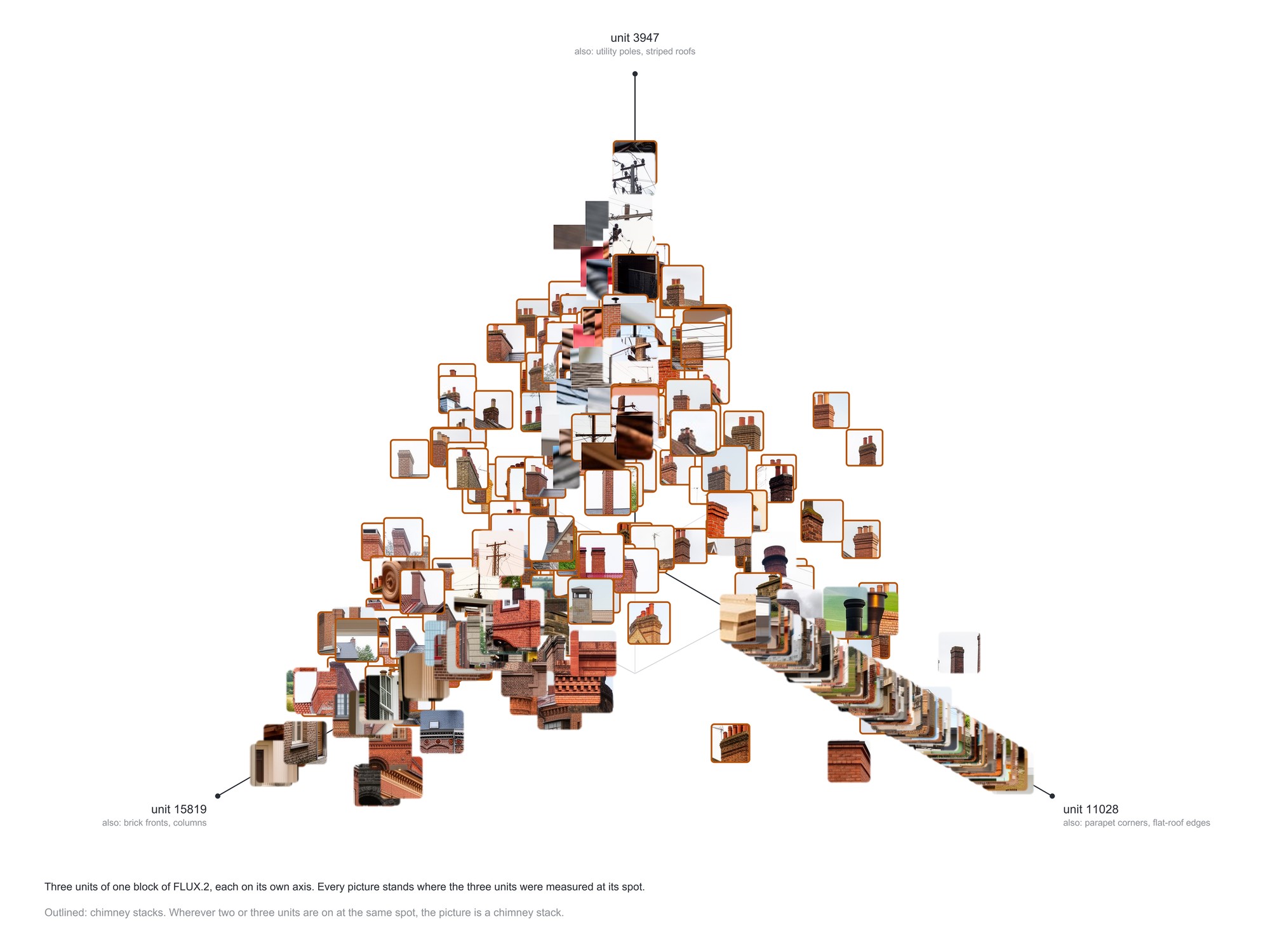}
\caption{\textbf{Three neurons, one element.} The three neurons as three axes; every image is a point, shown as the piece round its spot, where the three neurons were measured there. Axes are ranks, because by value all strongest images lie within twice the threshold. Chimney groups outlined.}
\end{figure}

\section{Controls at those spots; one neuron against several}\label{controls-at-those-spots-one-neuron-against-several}

\subsection{Size, basis, sign}\label{size-basis-sign}

\emph{From the points capture; one run.}

\textbf{Size.} The activation vector of s2 is larger at the chimney tokens than elsewhere: its norm is 32.6 at the
median (quartiles 31.1 to 34.0) against 24.5 at other tokens (21.8 to 27.7). Size alone does not give the
count. At the 2,634 other tokens whose norm reaches the lower quartile of the chimney tokens, 3 neurons
exceed their threshold at the median (1 to 7), against 15 at the chimney tokens. Among other tokens the rank
correlation between norm and the number of neurons above threshold is 0.46.

\textbf{Basis.} Is the count a property of neurons? We apply one rule to the 18,432 neurons and to 18,432 random
unit directions in the same space: a unit stands out at a token when it is above its own 99.9th percentile of
the 29,504 other tokens, so that chance gives 18.4 units per token in either basis. At a chimney token 102
neurons stand out at the median (71 to 149) and 69 random directions (35 to 108). 98 neurons and 46 random
directions stand out at a quarter or more of the 209 tokens, 4 and 3 at half or more. The unit that is best
on one half of the places finds, on the other half, 62\% of the chimney tokens if it is a neuron and 55\% if
it is a random direction. Most of what the count of Appendix~C shows is therefore a property of the token:
at these spots the block's activation is displaced so far from its usual range that it shows along any
direction. The neuron basis shows it more, by about half in the number of units and by a few points for the
best unit.

\textbf{Sign.} Under the same rule on the low side (below the 0.1th percentile), 88 neurons stand out at a chimney
token (58 to 130) against 58 random directions; 66 neurons do so at a quarter or more of the tokens. The best
falling neuron, chosen on one half of the places, finds 68\% of the chimney tokens on the other, no fewer than
the best rising one (62\%). The counts of Appendix~C, which use positive values and a table of maxima,
see half of each neuron.

\subsection{One neuron against several}\label{one-neuron-against-several}

If the element were a direction that no neuron shows well, neurons fitted together should find it where the
best neuron does not (Gurnee et al., 2023). The places are split in two halves twenty times. On one half we
choose the best single neuron and, for k = 1 to 1,000, fit a logistic probe on the k neurons with the largest
difference of means; on the other half each is asked to find the 209 chimney tokens among about 14,700 other
tokens. The table gives means and standard deviations over the twenty splits.

\begin{center}
\small
\begin{tabular}{@{}>{\raggedright\arraybackslash}p{5.0cm}>{\raggedleft\arraybackslash}p{3.0cm}>{\raggedleft\arraybackslash}p{3.0cm}>{\raggedleft\arraybackslash}p{4.2cm}@{}}
\toprule
\multicolumn{1}{@{}>{\raggedright\arraybackslash}b{5.0cm}}{} & \multicolumn{1}{>{\raggedleft\arraybackslash}b{3.0cm}}{found at 1 in 1,000} & \multicolumn{1}{>{\raggedleft\arraybackslash}b{3.0cm}}{found at 1 in 100} & \multicolumn{1}{>{\raggedleft\arraybackslash}b{4.2cm}@{}}{AUC against the three neurons' other points} \\
\midrule
best single neuron & 0.59 (0.11) & 0.94 (0.04) & 0.88 (0.07) \\
3 neurons, fitted & 0.69 (0.14) & 0.99 (0.01) & 0.97 (0.03) \\
5 neurons, fitted & 0.76 (0.05) & 1.00 (0.00) & 0.98 (0.01) \\
100 neurons, fitted & 0.75 (0.08) & 0.96 (0.02) & 0.96 (0.01) \\
1,000 neurons, fitted & 0.79 (0.07) & 0.96 (0.01) & 0.97 (0.01) \\
\bottomrule
\end{tabular}
\end{center}

A few neurons together find the element better than any one: 76\% against 59\% at the strict rate, with the
single neuron between 37\% and 74\% over the splits; nearly all against 94\% at one false alarm in a hundred;
and 0.98 against 0.88 when the negatives are the three neurons' other points. Beyond five neurons nothing is
gained. The strict rate has a ceiling we cannot remove here: the other tokens are random tokens of images
with chimneys, and unmarked chimneys among them count as false alarms.

The 38 neurons that exceed their threshold at a quarter of the spots are alike at these tokens. Their mean
pairwise correlation over the chimney tokens is 0.37 (random sets of 38 neurons: 0.00) and 0.08 over other
tokens; the participation ratio of their activity at chimney tokens is 4.6 of 38 (random sets: 9.3). The
response is shared among dozens of neurons and spans about five dimensions. Section~7 takes them out.

Taken together: no single neuron carries this element, a handful fitted together nearly do, and dozens move
with them. This is what a direction, or a small subspace, read through an oblique basis looks like. It is not
what one neuron per feature looks like, and it is not a code hidden from the neurons either, since three
neurons each find more than 60\% of it on the full data.

\section{At the marked elements: all counts}\label{at-the-marked-elements-all-counts}

\emph{One run. Block s2, step 8 of 14; thresholds as in Section~3.4.}

Everything so far was counted at spots that neurons chose. Here the chimneys are those a reader marked: 503
chimneys in 165 of the 307 images (98 places), 419 of them in images of the corpus and 84 in images from
written prompts, where a chimney often fills much of the frame.

\textbf{The count is smaller.} At a marked cell a median of 2 neurons exceed their threshold (quartiles 1 to 4),
against 1 at unmarked cells (0 to 2). A chimney has many cells and a neuron's response does not cover them
all, so we also read each chimney at its strongest cell: 12 neurons exceed their threshold there (5 to 21),
against 5 (2 to 12) at the strongest cell of an unmarked window of the same height and width in the same
image. Within one cell of some part of a chimney 51 neurons do so (23 to 84). The 15 neurons at a token and
0 elsewhere of Appendix~C were the view from the neurons' own strongest spots; from the chimneys the
figure is 12 against 5.

\textbf{No neuron responds at most chimneys.} Counting a neuron at a chimney when it exceeds its threshold
within one cell of it, 205 neurons do so at 5\% or more of the 503 chimneys, 82 at a tenth, 4 at a quarter
and none at half. Of the chimneys 22 have no neuron above threshold at any of their cells, and 3 none
within one cell.

\textbf{The neurons found first are precise and partial.} For the 38 neurons of Appendix~C, 87\% of the cells at
which a neuron exceeds its threshold in these images lie on a marked chimney (median; quartiles 81 to 92\%)
and 94\% within one cell of one (86 to 97\%). Each of them does so at 16\% of the chimneys (13 to 20\%). Where
such a neuron is above its threshold there is a chimney; at most chimneys it is not above its threshold.

\textbf{Several neurons find what one does not.} With 12 cells kept per chimney (4,926 cells) against 61,400
unmarked cells, and twenty splits of the 208 places in halves:

\begin{center}
\small
\begin{tabular}{@{}>{\raggedright\arraybackslash}p{6.2cm}>{\raggedleft\arraybackslash}p{2.1cm}>{\raggedleft\arraybackslash}p{2.0cm}>{\raggedleft\arraybackslash}p{1.4cm}>{\raggedleft\arraybackslash}p{3.1cm}@{}}
\toprule
\multicolumn{1}{@{}>{\raggedright\arraybackslash}b{6.2cm}}{} & \multicolumn{1}{>{\raggedleft\arraybackslash}b{2.1cm}}{found at 1 in 1,000} & \multicolumn{1}{>{\raggedleft\arraybackslash}b{2.0cm}}{found at 1 in 100} & \multicolumn{1}{>{\raggedleft\arraybackslash}b{1.4cm}}{AUC} & \multicolumn{1}{>{\raggedleft\arraybackslash}b{3.1cm}@{}}{AUC against the other four elements} \\
\midrule
best single neuron & 0.44 (0.03) & 0.57 (0.02) & 0.875 & 0.87 \\
5 neurons, fitted & 0.50 (0.05) & 0.73 (0.02) & 0.941 & 0.92 \\
10 neurons, fitted & 0.58 (0.04) & 0.78 (0.02) & 0.969 & 0.93 \\
100 neurons, fitted & 0.61 (0.05) & 0.81 (0.03) & 0.980 & 0.96 \\
1,000 neurons, fitted & 0.47 (0.08) & 0.75 (0.03) & 0.974 & 0.96 \\
1,000 neurons, summed by difference of means & 0.67 (0.03) & 0.80 (0.02) & 0.975 & 0.91 \\
\bottomrule
\end{tabular}
\end{center}

The best single neuron finds 44\% of chimney cells at the strict rate and 57\% at one false alarm in a
hundred; a hundred neurons fitted together find 61\% and 81\%. The gain continues to about a hundred neurons,
not five as at the neurons' own spots (Appendix~D), and the fit on a thousand overfits. The rates have a
ceiling in the marks: a rectangle holds cells that are not chimney, which no detector can find. Without the
47 images of the first spots the chimneys are 333 and the figures 0.33 and 0.48 for the best neuron, 0.51
and 0.75 for a hundred fitted.

\textbf{The basis.} Under the one rule of Appendix~D, 37 neurons stand out at a chimney cell (quartiles 15 to
84) and 33 random directions (8 to 72), where chance gives 18.4; 8 neurons and 2 random directions stand out
at a quarter of the cells; the best unit finds 41\% as a neuron and 29\% as a random direction. For the other
elements the neurons are further ahead: at a utility pole 41 neurons against 18 random directions, at a
lamp 41 against 12 (best unit 34\% against 8\%). The low side is as before: 38 neurons fall below their 0.1th
percentile at a chimney cell.

\textbf{Other elements, and the author's own marks.} Utility poles (104 in 42 images): 15 neurons at the strongest
cell against 3 in a window as large; best single neuron 35\% at the strict rate, a thousand fitted 62\%. Lamps
(138 in 87 images): 18 against 5; 29\% for the best neuron, 51\% for a thousand summed. These marks are the
readers' alone. On the 25 images the author marked (43 chimneys in 14 images, all their cells
kept): 11 neurons at the strongest cell against 6 in a window as large; one chimney with no neuron above
threshold; the best single neuron 38\% (standard deviation 0.09 over the splits), a thousand fitted 76\%; the
38 neurons with 90\% of their cells on a chimney, each at 19\% of the chimneys.

\textbf{Other blocks, and the last step.} The same count for the chimney, with each block's own thresholds and
the thresholds of the last step where the last step is read. Medians with quartiles; rates as in the table
above, with the standard deviation over twenty splits.

\begin{center}
\small
\begin{tabular}{@{}>{\raggedright\arraybackslash}p{7.4cm}>{\raggedleft\arraybackslash}p{1.85cm}>{\raggedleft\arraybackslash}p{1.85cm}>{\raggedleft\arraybackslash}p{1.85cm}>{\raggedleft\arraybackslash}p{1.85cm}@{}}
\toprule
\multicolumn{1}{@{}>{\raggedright\arraybackslash}b{7.4cm}}{} & \multicolumn{1}{>{\raggedleft\arraybackslash}b{1.85cm}}{s0, step 8} & \multicolumn{1}{>{\raggedleft\arraybackslash}b{1.85cm}}{s1, step 8} & \multicolumn{1}{>{\raggedleft\arraybackslash}b{1.85cm}}{s2, step 8} & \multicolumn{1}{>{\raggedleft\arraybackslash}b{1.85cm}@{}}{s2, step 14} \\
\midrule
neurons above threshold at a chimney's strongest cell & 5 (3 to 9) & 10 (5 to 15) & 12 (5 to 21) & 9 (5 to 15) \\
in an unmarked window as large & 3 (1 to 7) & 4 (2 to 9) & 5 (2 to 12) & 4 (2 to 8) \\
chimneys of 503 with no neuron above threshold & 29 & 17 & 22 & 11 \\
neurons at a tenth, a quarter, half of the chimneys & 22, 0, 0 & 55, 3, 0 & 82, 4, 0 & 63, 3, 0 \\
stand out at a chimney cell: neurons, random directions & 41, 59 & 46, 36 & 37, 33 & 40, 27 \\
best rising unit: neuron, random direction & 0.26, 0.40 & 0.38, 0.35 & 0.41, 0.29 & 0.39, 0.29 \\
best falling unit: neuron, random direction & 0.49, 0.42 & 0.52, 0.41 & 0.37, 0.36 & 0.39, 0.40 \\
best single rising neuron, found at 1 in 1,000 & 0.27 (0.03) & 0.24 (0.13) & 0.44 (0.03) & 0.42 (0.02) \\
100 neurons fitted, found at 1 in 1,000 & 0.62 (0.02) & 0.59 (0.05) & 0.61 (0.05) & 0.59 (0.05) \\
the same two at 1 in 100 & 0.44, 0.79 & 0.54, 0.80 & 0.57, 0.81 & 0.53, 0.80 \\
the same two without the 47 images, at 1 in 1,000 & 0.21, 0.53 & 0.34, 0.51 & 0.33, 0.51 & 0.34, 0.48 \\
\bottomrule
\end{tabular}
\end{center}

At the last step the count is the same in kind: 9 neurons at a chimney's strongest cell against 4 in an
unmarked window, no neuron at half of the chimneys, the best single neuron at 42\% against 59\% for a hundred
fitted. The 38 neurons of Appendix~C, read with the thresholds of the last step, have 79\% of their cells
above threshold on a marked chimney (quartiles 66 to 90\%) and each is above threshold at 10\% of the chimneys
(8 to 13\%). Reading an intermediate state against the finished image (Section~3.1) does not make the result.

Across the three blocks, what a hundred neurons fitted together find is level: 62, 59 and 61\% of chimney
cells at the strict rate, 79, 80 and 81\% at one false alarm in a hundred. What one neuron finds is not. In
s0 the best rising neuron finds 27\% (21\% without the 47 images of the first spots), in s2 44\% (33\%); in s1
the choice of the neuron is unstable over the splits (24\%, standard deviation 0.13; 34\% without the 47
images), so we do not order s1 and s2. The 47 images were found through neurons of s2 and favour that block:
without them the hundred fitted stand at 53, 51 and 51\%. In s0 the neurons are not ahead of a random basis
at all: 59 random directions stand out at a chimney cell against 41 neurons, with a wide spread (quartiles 9
to 254 for the random directions, 20 to 69 for the neurons), and the best random direction finds 40\% where
the best rising neuron finds 26\%. In s0 and s1 the best single unit is a neuron that falls at chimneys (49\%
and 52\%, on one split). The table of fitted neurons above takes rising neurons only, so in these two blocks
it understates what one neuron finds.

On this one element, then, the chimney can be read from all three blocks alike by many neurons together,
and it lies nearer to single rising neurons in s2 than in s0. This is one run for each column and one draw
of the random directions.

\section{The census, the spread of a neuron's images, and new images}\label{the-census-the-spread-of-a-neurons-images-and-new-images}

\subsection{A census of a block}\label{a-census-of-a-block}

To count without naming, we group the spots of a block by the neurons that respond there. The 18,432 neurons
of s2 with their 160 strongest images give 2,949,120 events on 651,131 spots; the 620,574 spots at which two
or more neurons have the image among their 480 strongest are described by those neurons, each weighted by its
rarity, reduced to 256 dimensions and grouped by k-means into a set number of groups (1,024; 256 for
comparison). A second seed finds 634 of the 1,024 groups again at a Jaccard overlap of 0.5 or more (62\%). The
grouping as a whole is not stable (adjusted Rand index between seeds 0.44, and 0.52 at 256 groups): it is a
cut through a continuum of co-activation, built from peaks. We call its groups co-activation groups, not
features.

\subsection{Over how many groups a neuron's strongest images spread}\label{over-how-many-groups-a-neurons-strongest-images-spread}

For every neuron we take the co-activation groups in which its 160 strongest images fall and compute the
effective number of groups (the exponential of the entropy of its shares). The median over the 18,432
neurons of s2 is 29.4 (quartiles 17.4 to 43.0); when the events are dealt out to neurons at random it is
131.4 (Figure~14). At 256 groups the two numbers are 14.0 and 79.5. The ratio to the random deal is about a
fifth at both grains (0.22 and 0.18), and the order of the neurons is the same (rank correlation 0.94). In
four other blocks the medians are 36, 36, 46 and 49 against 118 to 133 (s0, s1, s11, s12).

The number is not a count of features. It grows with the number of groups, it counts one thing in several
contexts as several (the chimney falls into three groups), a third of the groups are not found again by a
second seed, and by the arithmetic of Appendix~B a neuron with fewer than 160 images of its thing must fill
the list with others. What the measure supports is narrower: a neuron's 160 strongest images are far from a
random sample of spots and are not one co-activation group.

Examples, with names by eye: neuron 3947 has 97 of its 160 strongest images in three chimney groups of the
census, 25 in tiled roofs seen close, 8 in dark wood, 7 in utility poles, 6 in brick stacks (the census
groups differ from the sorting of Appendix~C). A neuron near the median (1177; 28.4; chosen because its
largest groups can be named) has its images in 49 groups. At the extremes stand a neuron of one edge of the
frame (1.5) and a neuron with 160 images in 111 groups (94.2, against 126.3 dealt at random). On twelve
images per neuron, seen by eye and not blind, the top images of most of the 16 leading chimney neurons show
chimneys, and below the top six show a second thing with a name, four chimneys throughout, six mixed things.

\begin{figure}[t]
\centering
\includegraphics[width=\linewidth,height=0.78\textheight,keepaspectratio]{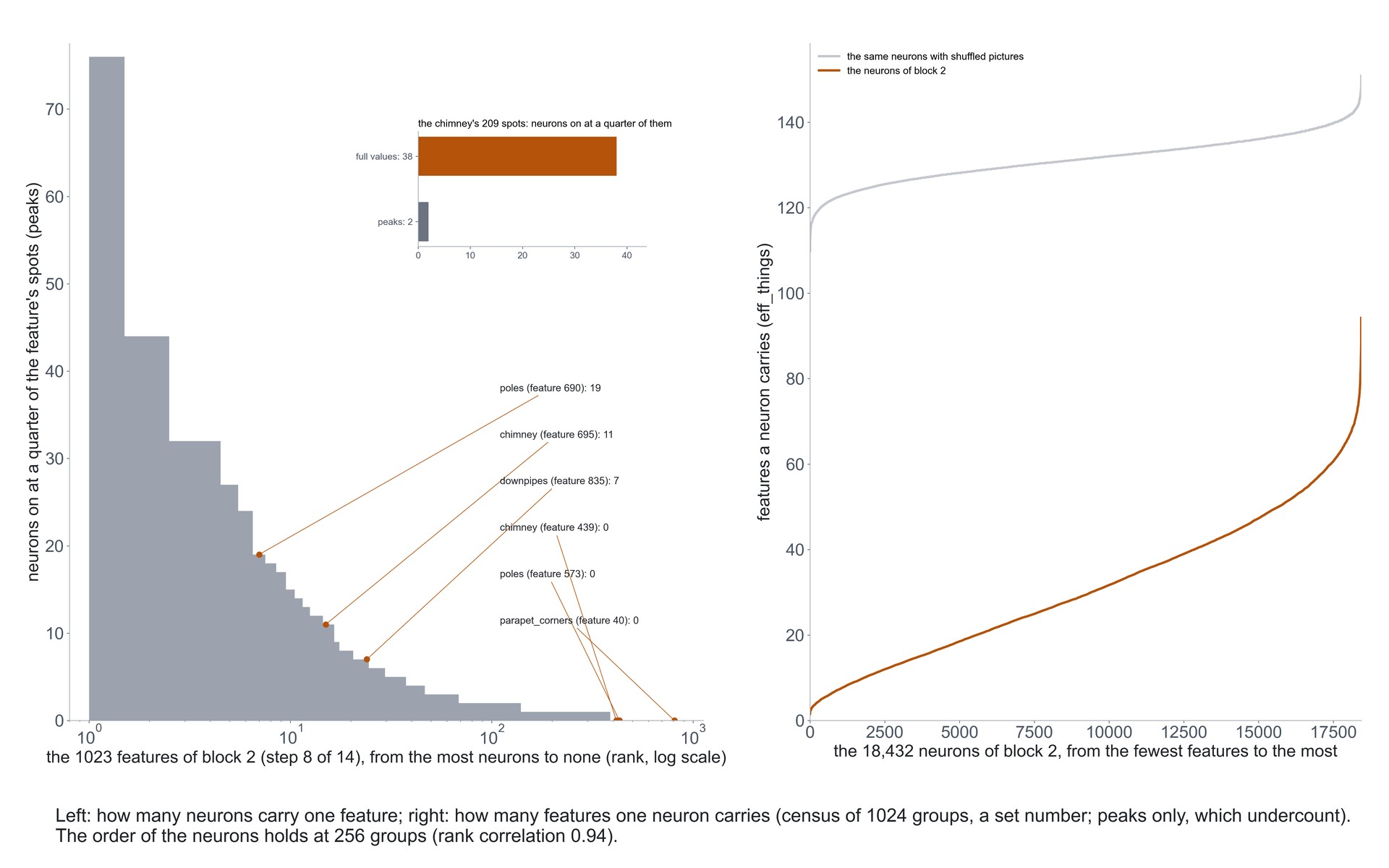}
\caption{\textbf{Spread of a neuron's strongest images.} Right: effective number of co-activation groups per neuron for the 18,432 neurons of s2, against the same events dealt at random. Left: neurons above threshold at a quarter of a group's spots, from peaks; inset: the chimney spots by peaks and by full values (2 against 38). The chart calls the groups features; eff\_things is the effective number of groups.}
\end{figure}

Set every group against every neuron and the table has no diagonal (Figure~15). With a mark where two or more of a neuron's 160 strongest images lie at a group's spots, a neuron reaches 22 groups at the median (up to 42) and a group 293 neurons (up to 5,205); no group has a neuron of its own.

\begin{figure}[t]
\centering
\includegraphics[width=\linewidth,height=0.78\textheight,keepaspectratio]{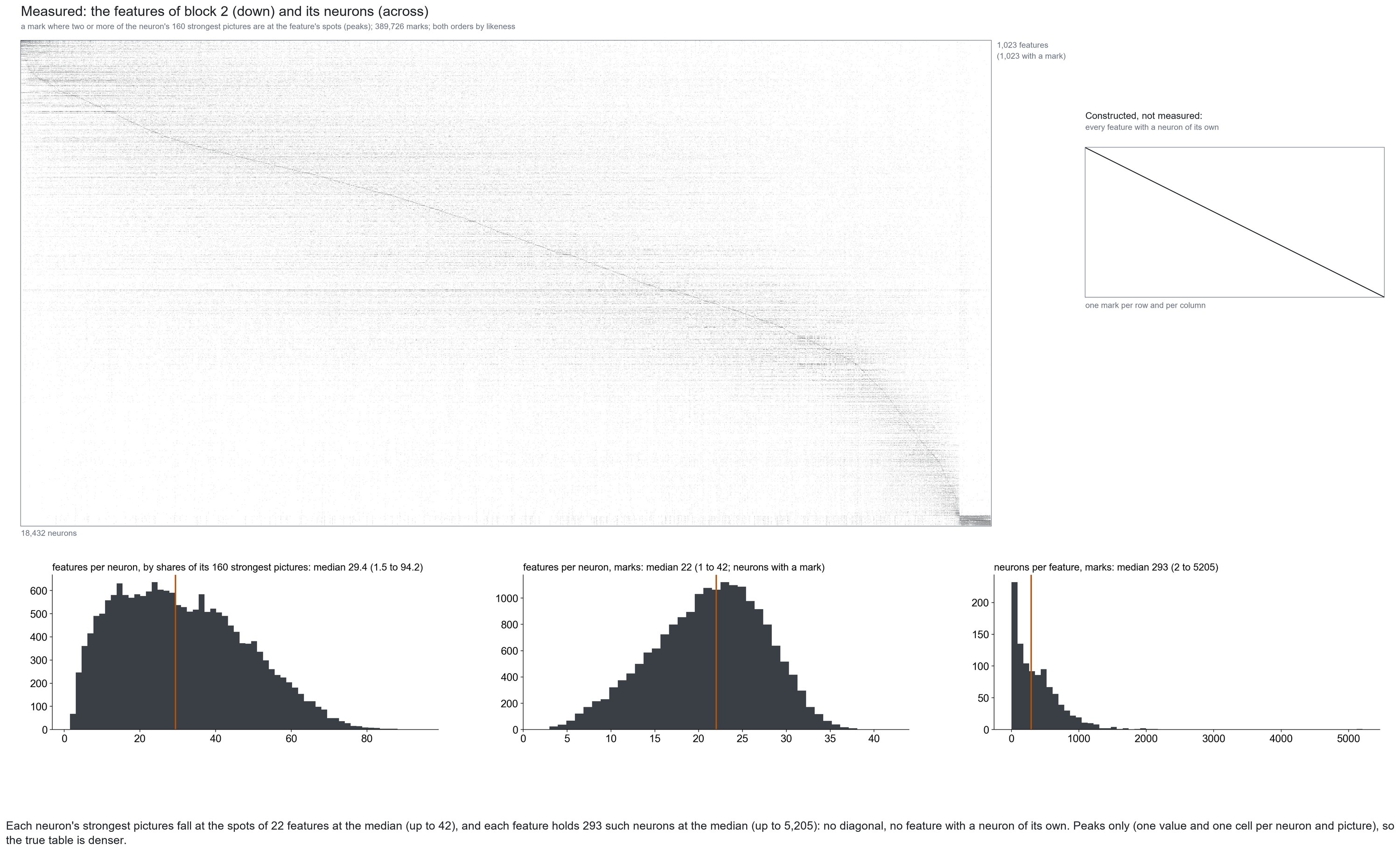}
\caption{\textbf{Groups against neurons: no diagonal.} Every census group of s2 (down) against every neuron (across), with a mark where two or more of the neuron's 160 strongest images lie at the group's spots; both orders by likeness. Beside it, constructed and not measured, the diagonal that one neuron per group would give. Below: groups per neuron by shares (median 29.4), groups per neuron by marks (median 22, up to 42), neurons per group (median 293, up to 5,205). Read from peaks, so the true table is denser. The chart calls the groups features.}
\end{figure}

\subsection{New images}\label{new-images}

To test whether the groups are a property of the 10,000 images, we drew 800 images from 400 written prompts
with two seeds each: 40 building parts, each from ten sides of the life round it, with a setting, a scale and
a time or weather laid out by code (settings and times balanced, scales from 20 to 118 prompts). After the
screen 784 remain. A census of old and new images together (6,121) finds 653 groups again with a second
seed: none of new images only, 31 of old only, 622 of both; the new images are 12.8\% of the universe and hold
14.5\% of the grouped spots.

Do the groups follow what was asked? For every label value we count the groups in which its images are more
frequent than in 200 shuffles of the labels. The two seeds of a prompt fall into the same group in 31.5\% of
cases, where a group holds 6.7\% of the new images on average, so a shuffle over single images lets a pair
pass by itself: it gives 34 of 40 building parts above chance. With the two images of a prompt kept together,
all 10 sides of life and all 10 settings pass, 6 of 7 scales, 6 of 8 times, and 20 of 40 building parts. The
chimney is among the twenty that fail: the prompts that ask for a chimney do not land in the groups of
Appendix~C more often than chance. The labels say what an image was asked to show; in 66 of the 400 prompts
both images show the part only partly.

A second set of 800 images holds a thing instead of a building part across ten prompts (40 things of the
making, use and ageing of buildings: a trowel, a lamp, lichen). In the census of all three sets, taken thing
by thing, only two groups hold a thing: one has 17 of the 20 images of potted plants, one 18 of 20 for
cooking and for soot. At 1,024 groups a thing of 20 images among 6,874 is below the grain: when the spots
of the new images are grouped by themselves (512 groups, one seed), 5 things reach an F1 of 0.5 or more and
14 reach 0.3. Co-activation groups at this grain are kinds of thing and kinds of photograph, not things.

\section{The intervention: sizes and pixels}\label{the-intervention-sizes-and-pixels}

The test images, the neuron lists and the direction were fixed, by a script with a set seed, before any image was changed. The best single neuron is the rising neuron that finds most chimney cells above the 99.9th percentile of unmarked cells in the 238 images of other places (it is not one of the 38); the hundred neurons are the rising neurons with the largest standardised difference of means there (8 of the 38 are among them). The table gives, for every version, the size of the edit (its dose: the norm of what it changes at a token, median over tokens and steps, and at step 8 at chimney cells and elsewhere), the mean absolute difference of the image to the unchanged one (0 to 255) inside the marked chimney cells and in the rest, and the blind count of Section~7.

\begin{center}
\small
\begin{tabular}{@{}>{\raggedright\arraybackslash}p{3.2cm}>{\raggedleft\arraybackslash}p{1.6cm}>{\raggedleft\arraybackslash}p{3.2cm}>{\raggedleft\arraybackslash}p{2.4cm}>{\raggedleft\arraybackslash}p{1.9cm}>{\raggedleft\arraybackslash}p{2.1cm}@{}}
\toprule
\multicolumn{1}{@{}>{\raggedright\arraybackslash}b{3.2cm}}{taken out} & \multicolumn{1}{>{\raggedleft\arraybackslash}b{1.6cm}}{dose, median} & \multicolumn{1}{>{\raggedleft\arraybackslash}b{3.2cm}}{at step 8: chimney cells, elsewhere} & \multicolumn{1}{>{\raggedleft\arraybackslash}b{2.4cm}}{pixels changed: chimney cells, rest} & \multicolumn{1}{>{\raggedleft\arraybackslash}b{1.9cm}}{chimneys marked again, of 132} & \multicolumn{1}{>{\raggedleft\arraybackslash}b{2.1cm}@{}}{95\% interval over images} \\
\midrule
nothing (read again) & 0 &  &  & 127 & 91 to 100\% \\
the best single neuron & 0.03 & 0.10, 0.03 & 2.1, 1.5 & 128 & 94 to 99\% \\
the 38 neurons & 0.82 & 1.08, 0.73 & 3.0, 2.2 & 128 & 93 to 100\% \\
38 other neurons, three draws & 1.22, 0.67, 1.11 & 1.79, 1.05; 0.74, 0.60; 0.98, 0.98 & 3.3, 2.8; 2.5, 2.0; 3.4, 2.5 & 123, 125, 127 & 87 to 99\% \\
100 chimney neurons & 1.52 & 4.56, 1.39 & 4.5, 3.0 & 130 & 96 to 100\% \\
the chimney direction & 1.79 & 6.95, 1.56 & 6.7, 3.1 & 121 & 86 to 96\% \\
a random direction of the same size, three draws & 1.81, 1.81, 1.81 & 7.02, 1.59; 6.80, 1.57; 7.17, 1.58 & 5.6, 3.0; 7.3, 3.1; 6.1, 3.1 & 124, 118, 122 & 82 to 98\% \\
\bottomrule
\end{tabular}
\end{center}

For scale: a token's activation deviates from the mean over tokens (taken over the dictionary images of Appendix~H) by a median norm of 24.7 at chimney cells and 22.4 at unmarked cells, so the direction's edit takes away about 30\% of that norm at a chimney
cell and the 38 neurons about 4\%.

By pixels the fair pairs do not differ: inside the chimney cells the 38 neurons change more than their controls in 19, 26 and 18 of 40 images, the direction more than the random directions in 25, 19 and 23 (counted twice, by separate code). Against the unchanged images the direction costs chimneys in 6 images and adds none (p 0.03, one of ten such comparisons), and the random directions cost them in 4, 5 and 3.

Two more things the pixels show. Every edit changes the whole image, even one neuron at a dose of 0.03 (1.5
of 255 outside the chimney cells): the pass takes another course after any change. And under every edit,
controls included, the chimney cells change more than the rest (1.3 to 2.2 times), as small contrasted
elements do under any change.

\section{The dictionary}\label{the-dictionary}

The counts above take the neurons as they are. The instrument of the first account is a dictionary:
directions learned so that every token's activation is a sparse sum of a few of them (Cunningham et al.,
2023; Bricken et al., 2023). If features were neurons, a dictionary fitted on the block's 18,432 neuron
values should put its directions on single neurons. We fitted TopK sparse autoencoders (Gao et al., 2024; 32
active latents a token) on the SwiGLU output of s2 at step 8, from the 938 images for which every neuron was
recorded at every cell (352 of the first corpus, 586 new ones; 1,152 random cells of each; 850 images to
fit, 88 held out by place or prompt). The 307 marked images, and 84 further images of their places, were
kept out. Three sizes, two seeds each, and one size again on half of the images (two of the four pairs were counted twice, by separate code).

\textbf{Dimensions.} Of the variance of the neurons' values over tokens, 90\% lies in 1,195 principal components,
99\% in 5,873 and 99.9\% in 14,371. The stream the block reads is 6,144 wide: the SwiGLU is not linear, and
its output is not confined to that many dimensions.

\textbf{Features against neurons.} A latent counts as found again when the other seed has a decoder direction at
cosine 0.7 or more (matched one to one). For these we ask how the unit decoder direction d lies on the
neurons: whether one neuron holds half of it (largest squared weight 0.5 or more), and its participation
ratio \(1/\sum_i d_i^4\), the number of neurons it is spread over.

\begin{center}
\small
\begin{tabular}{@{}>{\raggedright\arraybackslash}p{4.7cm}>{\raggedleft\arraybackslash}p{1.8cm}>{\raggedleft\arraybackslash}p{1.9cm}>{\raggedleft\arraybackslash}p{1.3cm}>{\raggedleft\arraybackslash}p{2.3cm}>{\raggedleft\arraybackslash}p{2.4cm}@{}}
\toprule
\multicolumn{1}{@{}>{\raggedright\arraybackslash}b{4.7cm}}{latents} & \multicolumn{1}{>{\raggedleft\arraybackslash}b{1.8cm}}{held-out variance explained} & \multicolumn{1}{>{\raggedleft\arraybackslash}b{1.9cm}}{never active on held-out tokens} & \multicolumn{1}{>{\raggedleft\arraybackslash}b{1.3cm}}{found again} & \multicolumn{1}{>{\raggedleft\arraybackslash}b{2.3cm}}{of them one neuron (seed 0, seed 1)} & \multicolumn{1}{>{\raggedleft\arraybackslash}b{2.4cm}@{}}{neurons a latent is spread over, median} \\
\midrule
9,216 & 0.80 & 10\% & 3,180 & 86, 90 & 148, 149 \\
18,432 & 0.79 & 30\% & 4,362 & 52, 72 & 205, 195 \\
36,864 & 0.79 & 59\% & 3,934 & 41, 34 & 219, 229 \\
18,432, on half of the images & 0.75 & 39\% & 1,152 & 6, 9 & 190, 183 \\
the same directions after a random rotation of the 18,432 axes &  &  &  & 0 & 6,143 to 6,148 \\
random directions shaped by the neurons' variances (2,000) &  &  &  & 0 & 435 (277 to 566) \\
\bottomrule
\end{tabular}
\end{center}

The features this dictionary finds are spread over many neurons: a latent found again lies on 150 to 230 of
them, 68 to 82\% of the latents on more than a hundred, and 1 to 3 in a hundred are single neurons. Seen from
the neurons, 2 to 13 of the 18,432 have a latent of their own at cosine 0.9 and 41 to 109 at 0.7. But the
neurons are not arbitrary axes either. After a random rotation no latent lies on one axis and the median
spread is 6,145 (a random direction's, a third of 18,432). Part of that gap is the neurons' unequal
variances; directions drawn at random with those variances are spread over 435. The latents are about twice
as concentrated as that, and some are single neurons, which no random direction is. This is the second
method to say what Section~5.3 said by counting: a basis that is privileged and not aligned.

\textbf{How many features.} The number found again is a lower bound and no more. From half to all of the images
it rises from 1,152 to 4,362; the larger dictionaries explain no more variance, leave more latents unused
and find fewer again, so these sizes are limited by 850 images and not by the block. Whether the block holds
more features than it has neurons, the over-complete sense of superposition (Elhage et al., 2022), cannot be
read from this data. What is measured is the other half of that account: features that are not neurons.

\textbf{The chimney in the dictionary.} No latent is the chimney direction of Section~7: the nearest decoder
direction lies at cosine 0.41 to 0.56 in the eight dictionaries, the tenth nearest at 0.27 to 0.31. The
direction is itself spread (participation ratio 69, half of its squared norm on 60 neurons), 51\% of it on
neurons that fall at chimneys; the 38 neurons hold 1.9\% of it and the hundred neurons 15.6\%.

\textbf{At the marked chimneys.} The dictionaries never saw the 307 images. We read them there with the split of
Section~7: whatever is chosen or fitted is chosen or fitted on the 238 images of other places, and counted
on all 3,674 chimney cells and 78,312 unmarked cells of the 40 test images (one run).

\begin{center}
\small
\begin{tabular}{@{}>{\raggedright\arraybackslash}p{7.2cm}>{\raggedleft\arraybackslash}p{3.1cm}>{\raggedleft\arraybackslash}p{2.0cm}>{\raggedleft\arraybackslash}p{2.9cm}@{}}
\toprule
\multicolumn{1}{@{}>{\raggedright\arraybackslash}b{7.2cm}}{reading} & \multicolumn{1}{>{\raggedleft\arraybackslash}b{3.1cm}}{chimney cells found at 1 in 1,000} & \multicolumn{1}{>{\raggedleft\arraybackslash}b{2.0cm}}{at 1 in 100} & \multicolumn{1}{>{\raggedleft\arraybackslash}b{2.9cm}@{}}{chimneys of 132 with a cell found} \\
\midrule
best single neuron (neuron 732) & 21\% & 37\% & 73\% \\
the best neuron on the test images themselves (3685) & 28\% & 54\% & 59\% \\
the chimney direction & 42\% & 66\% & 73\% \\
100 neurons, fitted & 41\% & 73\% & 68\% \\
best single latent, in the six dictionaries & 34 to 50\% & 43 to 62\% & 72 to 77\% \\
100 latents, fitted & 23 to 48\% & 65 to 74\% & 51 to 80\% \\
\bottomrule
\end{tabular}
\end{center}

One latent finds as many chimney cells as the direction or a hundred fitted neurons, and about twice what the
best neuron finds; in six of the eight dictionaries the latent chosen on other places is also the best on the
test images. It is among a token's 32 active latents at a cell of 84 to 97\% of all 503 chimneys, and at
0.1 to 0.2\% of unmarked cells in the two smaller sizes (0.5 and 1.6\% in the largest). Its decoder direction lies on 133 to
350 neurons (35 in one dictionary), has 0.4 to 1.2\% of its squared norm on the 38 neurons and 4 to 8\% on the hundred, and
stands at cosine 0.34 to 0.49 to the chimney direction. The other seed has a direction at cosine 0.72 to 0.78
to it in four of the six dictionaries (0.68 and 0.50 in the others). The chimney is not one latent either:
8 to 15 latents of a dictionary each find a cell in half of the test chimneys.

Counted by chimney and not by cell, the readings do not differ: about three quarters of the chimneys have a
cell found, whichever reading is used, the single neuron included. A chimney offers 28 cells on average and
one cell above the cut is enough; at this cut about two unmarked cells of an image are above it too. What a
hundred neurons, the direction or a latent add to one neuron is the share of a chimney's cells they find.
These rates are lower than those of Appendix~E (44\% and 61\% there): here every cell of a chimney counts, so
large chimneys weigh more, none of the test images is one of the 47 images of the first spots, and it is one
split. The dictionaries explain the chimney cells less well than other cells (74\% of the variance about
the training mean against 80\%, 18,432 latents).

Limits. The recipe (loss summed over the neurons, batch 1,024, learning rate \(3\times10^{-4}\) with warm-up, no restart of
unused latents) was chosen on pilots after a first recipe collapsed, and the dictionaries fit their own
tokens about twice as closely as held-out ones. With more images the latents found again, and the chimney's
nearest latents, may change.

\end{document}